\documentclass{article} % For LaTeX2e
\usepackage{iclr2027_conference,times}

\usepackage{amsmath,amsfonts,bm}

\def\eqref#1{equation~\ref{#1}}
\def\1{\bm{1}}

\DeclareMathAlphabet{\mathsfit}{\encodingdefault}{\sfdefault}{m}{sl}
\SetMathAlphabet{\mathsfit}{bold}{\encodingdefault}{\sfdefault}{bx}{n}

\usepackage{hyperref}
\usepackage{url}
\usepackage{times}  % DO NOT CHANGE THIS
\usepackage{helvet}  % DO NOT CHANGE THIS
\usepackage{courier}  % DO NOT CHANGE THIS
\usepackage{graphicx} % DO NOT CHANGE THIS
\usepackage{algorithm}
\usepackage{algorithmic}
\usepackage{newfloat}
\usepackage{listings}
\usepackage{enumitem}
\usepackage{amsmath,amssymb,amsfonts}
\usepackage{booktabs}
\usepackage{multirow}
\usepackage{tikz}
\usepackage{wrapfig}
\usepackage{float}
\usepackage{subcaption}
\usepackage{colortbl}
\usepackage{xcolor}
\usetikzlibrary{positioning, arrows.meta, fit, backgrounds, calc, shapes.geometric, decorations.pathreplacing}

\title{Agent-as-a-Tool for Service Providers: \\ Capability Transfer and Token Savings at Scale}
\author{Hengyue Liang, Bingyu Jiang\thanks{Corresponding author.} ~\& Chirag Mandaviya~\& Giuseppe Carenini %\thanks{ Use footnote for providing further information about author (webpage, alternative address)---\emph{not} for acknowledging funding agencies.  Funding acknowledgements go at the end of the paper.} 
\\
Quick, Amazon Web Service\\
\texttt{\{hengyue, jbingyu, mandac, carenini\}@amazon.com} \\
}

\newcommand{\aat}{AaT}
\newcommand{\dte}{DTE}
\newcommand{\toolset}{\mathcal{T}}
\newcommand{\mc}{M_c}
\newcommand{\ms}{M_s}
\newcommand{\that}{\hat{t}}

\definecolor{supported}{HTML}{2E7D32}
\definecolor{notsupported}{HTML}{C62828}
\definecolor{partial}{HTML}{F57F17}
\definecolor{heatlow}{HTML}{FFF3E0}
\definecolor{heatmid}{HTML}{FB8C00}
\definecolor{heathigh}{HTML}{1B5E20}
\definecolor{lightgray}{HTML}{F5F5F5}

\iclrfinalcopy % Uncomment for camera-ready version, but NOT for submission.

\begin{document}

\maketitle

\begin{abstract}

As large language model (LLM) powered agents increasingly rely on external tools, should the tools for a dedicated service be exposed directly to the client agent's LLM (\emph{Direct Tool Exposure}, \dte), or should they be wrapped behind a capable inner agent to which the client delegates tasks (\emph{Agent-as-a-Tool}, \aat)? Existing studies predominantly take the client's perspective: given a fixed tool set registered with the client agent, they measure whether multi-agent orchestration improves the client's performance compared with a single LLM orchestrator. On the other hand, no existing study has quantified the benefit from the \emph{provider's} lens: what does a client agent gain / lose when a service provider offers a capable agent wrapper as a single registered tool instead of directly exposing all low-level tools? In this paper, we present the first systematic comparison of \dte~and \aat~from the provider's perspective through a dedicated, controlled experiment. Our central finding is that benefits for a client to use a service in terms of \aat~are predominantly explained by \emph{capability transfer}: wrapping tools behind a service agent enables the client agent to draw on the service agent's capabilities, largely independent of the client LLM's own capabilities. In addition, \aat~localizes the tool schema on the provider side: although the extra delegation layer adds token overhead on a small tool catalog, it shields the client from tool-schema growth, saving tokens when clients expose large tool catalogs directly.

\end{abstract}

% ============================================================
% INTRODUCTION
% ============================================================
\section{Introduction}
\label{sec:introduction}

Existing evaluations of multi-agent systems predominantly take the \emph{client's} perspective, asking whether a tool-using agent benefits from orchestration mechanisms such as spawning sub-agents or interacting with other agents~\citep{google2025scaling,qin2023toolllm}. These studies largely find that multi-agent orchestration does not reliably improve accuracy over a strong single agent~\citep{mast2025,tran2026singleagent}, even though agents wrapped as callable tools are widely deployed in practice, and supported by various agent tool calling contract, such as MCP~\citep{anthropic2024mcp}, A2A~\citep{google2025a2a}, and \texttt{Agent.as\_tool()}~\citep{openai2025agents,aws2025agents}. On the other hand, the complementary question from a \emph{service provider's} perspective is rarely asked: how does the provider's choice of service interface affect the quality received by downstream clients? A provider may expose the service's primitive tools directly (\emph{Direct Tool Exposure}, \dte), requiring the client agent to plan and execute the tool calls itself, or wrap those tools behind a dedicated agent that accepts a natural-language (NL) request (\emph{Agent-as-a-Tool}, \aat). For example, Playwright MCP~\citep{playwright_mcp_2025} directly exposes browser-interaction tools such as clicking and typing, whereas Browser Use~\citep{browser_use2024} accepts NL requests through a dedicated browsing agent. Both interfaces support web-browsing tasks, but they place responsibility for planning and tool use on opposite sides of the service boundary.

Figure~\ref{fig:architecture} illustrates this architectural difference. When the primitive tools, agent harness, and context-management policy are held fixed, the \dte~client and the \aat~inner service agent perform the same underlying tool-use loop. The distinguishing feature of \aat~is the additional NL delegation boundary: instead of executing the task directly, the client communicates the task to the inner service agent, which then performs the tool-use steps. The central question is therefore what performance difference this NL delegation induces. To characterize this difference cleanly, we study a \emph{single service-local} regime in which a task can be fully expressed in one request and completed using one provider's tools. The client need not inspect intermediate state or interleave calls to other services. The provider controls the service's APIs, schemas, policies, and recovery procedures and may encode them in the inner agent. Consequently, the client can issue one outer delegation call while the inner agent takes multiple reasoning and tool-use steps. This deliberately scoped setting isolates the service-exposure boundary from iterative and cross-service orchestration\footnote{We view service-local requests as the units from which multi-service workflows are composed. This is a scope assumption: whether our findings carry over to such compositions is not tested here (\S\ref{sec:conclusion}).}.

Intuitively, a weak client that delegates the task to a strong service agent should inherit that agent's performance. This intuition, however, presupposes that the NL delegation boundary is nearly lossless: the client must relay the task without omitting or distorting its details, and the inner agent must perform as well on the relayed request as it would on the original. To our knowledge, no prior work has measured this loss. Within the single service-local regime, we therefore conduct a 41{,}250-run factorial experiment comparing \aat~and \dte~across five client models from three families and 250 tasks spanning five complexity tiers (tool-calling depth 2--20). The tasks run on a simulated document-management application with 21 primitive tools and deterministic gold states. Our results show that the boundary is nearly lossless for the strongest model: clients of widely differing capability converge to almost the same success rate when delegating to it, approaching that model's own direct performance. However, the boundary is not universally free: for a second strongest model, we observe a modest cost. Considered jointly, these results reconcile the two observations above. Holding the LLM model fixed, the a wrapper agent on the service side (\aat) confers no intrinsic accuracy advantage, consistent with client-side studies; when models are different between the client and the service agents, capability transfer is the primary way in which \aat~can benefit a provider's downstream clients, which existing studies cannot observe. Specifically, this paper makes the following \textbf{contributions}:

\begin{figure*}[tb]
\centering
\includegraphics[width=0.8\textwidth]{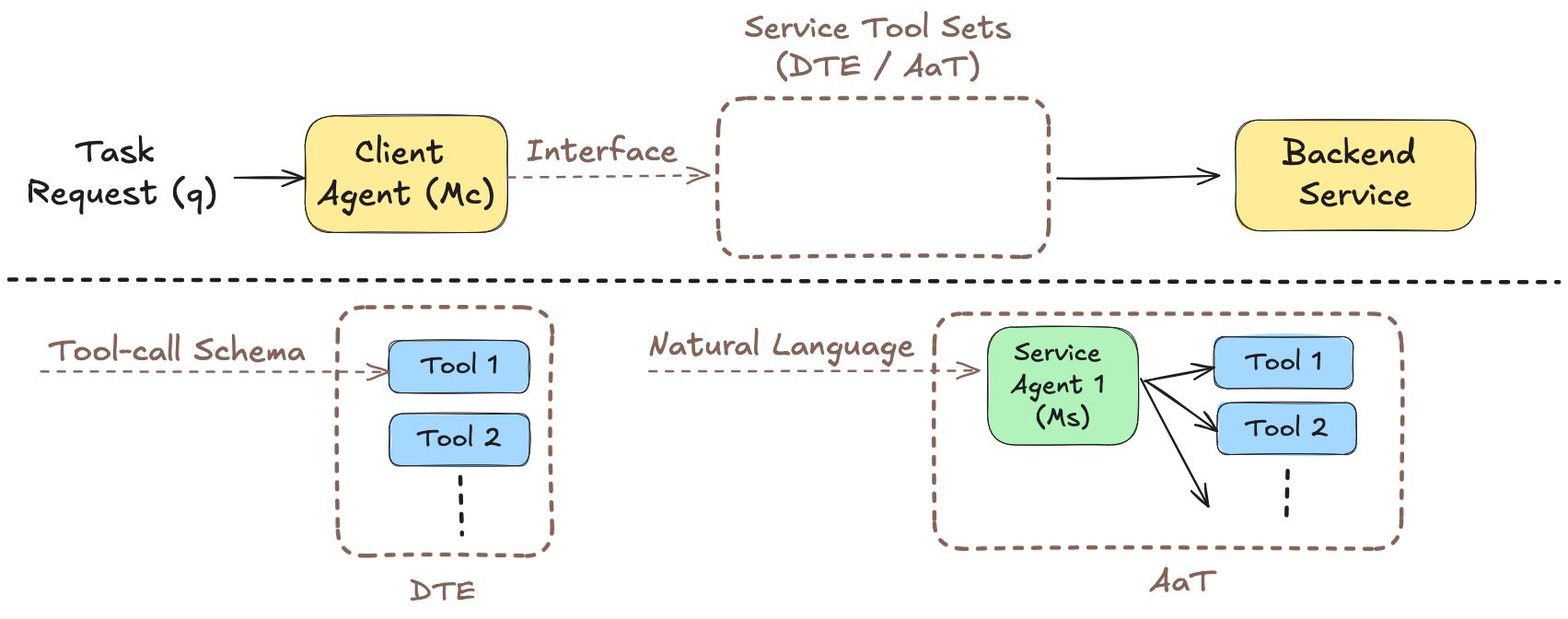}
\caption{\textbf{Direct Tool Exposure (\dte) vs. Agent-as-a-Tool (\aat).} Top: a client agent $M_c$ calling tools to complete a task $q$. Bottom-left (DTE): raw tools (for a single service) are directly exposed to the client agent and the client must plan, select tools, and recover from errors itself. Bottom-right (AaT): the tool system for a dedicated service is wrapped behind one callable agent (as a tool) instead — the client sends a single natural-language request, and an inner service agent $M_s$ handles planning, tool selection, and error recovery.} 
\label{fig:architecture}
\end{figure*}

\begin{enumerate}[leftmargin=*]
    \item We present the first controlled provider-side comparison of \aat~and \dte, combining a formal framework; a matchup classification methodology that separates the effect of the delegation boundary from capability transfer and can be reused to decompose reported multi-agent gains; a factorial experimental design; and a benchmark with deterministic gold states that we plan to open-source.
    \item We show that \aat~primarily transfers the inner model's capability: weak clients benefit substantially from a strong inner agent, whereas same-model controls for the client agent and the service agent show that delegation itself confers no intrinsic accuracy advantage.
    \item We show that recent frontier LLMs are highly capable of selecting the correct tools from descriptions as the exposed tool surface grows. Consequently, \aat~localizes the tool schema when services are exposed as individual agents: it shields the client from primitive tool-schema growth while preserving accuracy over the tested ranges, potentially bringing token efficiencies by reducing the size of tool schema.

\end{enumerate}

% ============================================================
% RELATED WORK
% ============================================================
\section{Related Work}
\label{sec:related}

\textbf{Agent architectures and orchestration.}
Multi-agent LLM systems span diverse orchestration patterns~\citep{guo2024survey,tran2025survey}: HuggingGPT~\citep{shen2023hugginggpt} routes tasks to specialist models; Magentic-One~\citep{fourney2024magentic} formalizes an orchestrator-worker pattern; AutoGen~\citep{wu2023autogen}, MetaGPT~\citep{hong2024metagpt}, and ChatDev~\citep{qian2024chatdev} explore conversation-driven and role-based collaboration. However, empirical evidence increasingly challenges multi-agent complexity. MAST~\citep{mast2025} reports high failure rates across state-of-the-art frameworks, and budget-controlled studies question whether coordination helps once strong single-agent baselines are matched for compute~\citep{tran2026singleagent,google2025scaling}. \citet{jwalapuram2026illusion} diagnose the excess cost of automatically designed systems as ``architectural bloat'': generated topologies collapse into stochastic sampling. Their control complements ours---they fix the backbone and equalize the inference budget to separate compute from coordination, whereas we fix the client and vary the inner model to separate architecture from capability transfer. A concurrent theoretical account~\citep{yu2026infobottleneck} formalizes why: under unbounded inter-agent communication bandwidth, a multi-agent system is provably equivalent to a single agent with the same context; any genuine multi-agent advantage must come from bandwidth-constrained, lossy communication rather than from task decomposition itself. Cognition~\citep{cognition2025dont} now recommends defaulting to simpler architectures. Yet all evaluate from the \emph{client's} perspective and typically hold the backbone model fixed across agents. Our same-model controls are consistent with their finding that the architecture itself adds little accuracy, while our cross-capability matchups measure the capability transfer that a fixed-backbone design cannot reveal---the complementary \emph{provider-side} question.

\textbf{Tool use in LLMs.}
LLM tool use has evolved from self-taught invocation~\citep{schick2023toolformer} and interleaved reasoning-acting~\citep{yao2023react} to systems scaling to thousands of APIs~\citep{patil2024gorilla,qin2023toolllm} with benchmarks standardizing evaluation~\citep{patil2025berkeley}. This line of work addresses \emph{how well} models call tools, whereas our work addresses the orthogonal question of \emph{how a provider should expose its tools (\dte~vs. \aat).} Prior work reports that tool-selection accuracy degrades as the candidate pool grows~\citep{huang2024metatool,gan2025ragmcp,paramanayakam2025less}. Both Anthropic and OpenAI now advise limiting the number of tools in context for accuracy reasons~\citep{anthropic2025advancedtools,openai2025functioncalling}, and client-side tool retrieval loads only the relevant schemas on demand~\citep{gan2025ragmcp,anthropic2025advancedtools}. \aat~instead scopes the schema on the provider side, through the interface the provider exposes. Our tool-count scaling experiment (\S\ref{sec:results:scaling}) therefore evaluates both accuracy and token cost as the exposed surface grows.

\textbf{LLM routing and cascading.}
A separate line of work routes or escalates individual queries to a stronger model based on predicted difficulty or cost: RouteLLM~\citep{ong2024routellm} trains a router offline on human votes over which of two models answered better, learning which queries the weak model handles without quality loss. More recent work formalizes the distinction between one-shot \emph{routing} (choosing a single model upfront) and sequential \emph{cascading} (escalating only after a cheaper model is tried)~\citep{moslem2026survey}. This literature shares our motivation of letting weak, cheap models borrow strong-model capability, but the mechanism differs fundamentally: routing and cascading select \emph{which whole model} answers a query before or during execution, whereas \aat~has one agent invoke \emph{another whole agent}, mid-task, as a callable tool with its own multi-step tool-use loop. Under \aat, the client never predicts which model a query needs---it only determines which \emph{tool} to call, with no router required.

\textbf{The Agent-as-a-Tool pattern: adopted but unevaluated.}
Hierarchical delegation, as part of a broader shift toward compound AI systems~\citep{zaharia2024compound}, has roots in TaskMatrix.AI~\citep{liang2024taskmatrix} and Chameleon~\citep{lu2023chameleon}, and was recently termed the ``sub-agent-as-tools paradigm''~\citep{aorchestra2026}. In practice, Agent-as-a-Tool (\aat) pattern is also generally available and supported by different vendors. E.g., OpenAI's Agents SDK~\citep{openai2025agents} and AWS's Strands Agents SDK~\citep{aws2025agents} provide \texttt{Agent.as\_tool()}, Google's Agent Development Kit~\citep{google2025adk} offers \texttt{AgentTool}, and the Model Context Protocol (MCP)~\citep{anthropic2024mcp} allows agent systems to be exposed as tool servers. Practitioner guidance already articulates the qualitative trade-off: \citet{google2025subagents} recommends agents-as-tools for encapsulated, stateless capabilities that run in an isolated context, and sub-agents for stateful processes that share the caller's context. Such guidance motivates the pattern, but it does not measure how much the NL delegation boundary costs, nor whether a client actually inherits the inner agent's capability across it. Despite widespread recognition of the \aat~framework, no prior work isolates \aat's effect on task success from the capability of the inner model, nor evaluates it from the provider's perspective. Systems employing \aat~report aggregate performance but do not vary the inner model or client systematically, leaving it impossible to attribute success to delegation versus capability transfer. Our $5 \times 5$ cross-product with matchup classification provides the first such decomposition.

% ============================================================
% FRAMEWORK AND RESEARCH QUESTIONS
% ============================================================
\section{Framework and Research Questions}
\label{sec:formulation}

\textbf{Task scope.} We take the provider's lens and consider a provider-owned service for which its customer client's request $q$ contains all task-specific context that the client must supply, and the service's tool set is sufficient to complete the task. The customer client need not inspect intermediate service state, revise $q$, or interleave calls to another service before completion. The provider controls the service interface and local execution guidance; we do not assume that the inner model has privileged knowledge of the task.

\textbf{Architecture Definitions.} Let $\toolset = \{t_1, t_2, \ldots, t_n\}$ be the set of $n$ primitive tools in a domain system, $\mc$ the client model, and $\ms$ the server (inner) model. \textbf{Direct Tool Exposure (\dte):} the client $\mc$ receives the full tool schema $\toolset$ and plans a sequence of tool calls $\langle t_{i_1}(\theta_1), t_{i_2}(\theta_2), \ldots \rangle$ directly to accomplish the task $q$. \textbf{Agent-as-a-Tool (\aat):} the client $\mc$ receives a \emph{single} tool $\that$ with interface $\that(q) \to r$, where $q$ is a natural-language (NL) request and $r$ is an NL response. In our operationalization, the client is able to invoke $\that$ once with the complete request; the server agent $\ms$ may then take multiple internal turns and tool calls over $\toolset$ before returning $r$; recall Fig.~\ref{fig:architecture} for the visual illustration.

\textbf{Notation for systems and capability.} We write \dte($M$) for the \dte~system whose client is model $M$, and \aat($\mc${$\to$}$\ms$) for the \aat~system in which client $\mc$ delegates to inner agent $\ms$; \aat($\cdot${$\to$}$\ms$) denotes the family of such systems over all clients. We write $M_1 \succ M_2$ when $M_1$ is more capable than $M_2$ under the fixed a-priori ranking of \S\ref{sec:models}, and $M_1 \simeq M_2$ when that ranking does not separate them.

\textbf{Analytical Cost Model.} Consider a provider whose catalog $\toolset_{\text{all}}$ spans $K$ services\footnote{See \S\ref{sec:introduction} for definition of "service".} and $N = |\toolset_{\text{all}}|$ tools in total. For a task requiring a ground-truth tool sequence of length $k$, the \textbf{\dte~token cost} is:

\begin{equation}
C_{\dte} = \sum_{j=1}^{k'_c} \bigl( |P_c| + |\toolset_{\text{all,schema}}| + |H^c_j| + |O^c_j| \bigr)
\label{eq:dte_cost}
\end{equation}

where $k'_c \geq k$ includes retries, and $P_c$, $\toolset_{\text{all,schema}}$, $H^c_j$, $O^c_j$ denote the client system prompt, the schema of all $N$ exposed tools, and the client's conversation history and output at turn $j$. The \textbf{\aat~token cost} splits into a thin client term and an inner term:

\begin{equation}
C_{\aat} = \underbrace{|P_c| + |\that_{\text{schema}}| + |q| + |r|}_{C_{\text{client}}} \;+\; \underbrace{\sum_{j=1}^{k'_s} \bigl( |P_s| + |\toolset_{\text{schema}}| + |H^s_j| + |O^s_j| \bigr)}_{C_{\text{inner}}}
\label{eq:aat_cost}
\end{equation}

where $\that_{\text{schema}}$ covers $K$ agent-tools, one per service. $C_{\text{inner}}$ is structurally analogous to $C_{\dte}$ but \emph{not} equal to it: the inner agent runs under its own prompt and its own trajectory, with its own retry count ($k'_s \neq k'_c$ in general), and sees only the $n$ tools of the invoked service. Two asymmetries follow. First, \dte~pays the full $N$-tool schema on \emph{every} one of its $k'_c$ turns, whereas \aat's client pays $|\that_{\text{schema}}| \ll |\toolset_{\text{all,schema}}|$ \emph{once} under the scoped interface above, since each agent-tool exposes a single string parameter while $\toolset_{\text{all,schema}}$ describes all $N$ tools and their typed arguments. Second, only $C_{\dte}$ grows with the catalog size $N$; $C_{\text{inner}}$ is pinned to $n$ and $C_{\text{client}}$ to $K$. Hence at a fixed small catalog ($N \approx n$) \aat~is a strict addition---the extra inference layer is unrecovered overhead---but the differing $N$-dependence implies a crossover, which we locate empirically in \S\ref{sec:results:scaling}.

\textbf{Matchup Classification.} Each \aat~configuration simultaneously varies two factors: the \emph{architecture} (NL delegation vs.\ direct tool access) and the \emph{model ($\mc$ or $\ms$) executing the tool calls}. To disentangle these sources of variation, we classify every \aat-vs-\dte~comparison using a fixed a-priori capability ranking of models (see \S\ref{sec:models}): \textbf{same-model} matchups ($\aat(\mc \!\to\! \mc)$ vs.\ $\dte(\mc)$) hold capability constant, estimating the net effect of the delegation boundary (NL serialization, formatting divergence, and the single outer-call constraint); \textbf{stronger-inner} matchups ($\ms > \mc$) test whether access to a more capable inner agent overcomes that boundary; and \textbf{weaker-inner} matchups ($\ms < \mc$) characterize the degradation boundary. The effect of capability-transfer can thus be revealed by combining the observations of the above matchups jointly.

\textbf{Research Questions (RQ).} The cost model reveals an inherent tension: \aat~simplifies the client interface at the expense of an additional NL delegation layer. Within the service-local scope above, we ask the following questions: \textbf{RQ1 (Task Success):} what is \aat's impact in terms of success rate, and what underlying mechanism drives such impact? \textbf{RQ2 (Token Cost):} under what regime does delegation call demonstrates pure token overhead? Can \aat~save tokens when the tool surface grows?

% ============================================================
% EXPERIMENTAL SETUP
% ============================================================
\section{Experimental Setup}
\label{sec:setup}

A fair comparison of \dte~and \aat~requires a testbed in which performance differences can be attributed to the architecture rather than to model strength, environment noise, or the task domain. Existing tool-use benchmarks are designed to score a single agent's tool calls, not to wrap the same tool set behind a provider-side agent and re-score it: BFCL~\citep{patil2025berkeley} and ToolBench~\citep{qin2023toolllm} lack persistent, verifiable end states and long-horizon depth, while $\tau$-bench~\citep{yao2024taubench} places a stochastic simulated user directly on the delegation boundary we aim to isolate (Appendix~\ref{app:requirements}). We therefore construct a simulated, controlled testbed.

\subsection{Simulated Controlled Testbed: Design Requirements and Instantiation}
\label{sec:benchmark}

\textbf{Design requirements.} Concretely, the testbed must: \textbf{(R1)} score deterministic persistent state; \textbf{(R2)} vary tool-call depth while keeping individual steps expertise-free; \textbf{(R3)} inject recoverable errors that require an alternative tool; \textbf{(R4)} provide a clean base tool surface that can be expanded with confusable neighboring services; \textbf{(R5)} avoid floor and ceiling effects across models; and \textbf{(R6)} reset exactly and cheaply at experimental scale. Appendix~\ref{app:requirements} lists full details why existing benchmarks do not suffice.

\begin{wraptable}{r}{0.49\textwidth}
% \vspace{-0.7\baselineskip}
\centering
\scriptsize
\setlength{\tabcolsep}{2pt}
\caption{Task complexity tiers. 50 tasks per tier, 250 total. Error triggers cause recoverable tool failures (e.g., protected-region violations).}
\label{tab:tiers}
\begin{tabular}{@{}llccc@{}}
\toprule
\textbf{Tier} & \textbf{Description} & \textbf{Depth} & \textbf{Errors} & \textbf{N} \\
\midrule
L1 & Multi-tool, single doc & 2--4 & No & 50 \\
L2 & Multi-document ops & 3--6 & No & 50 \\
L3 & Error-prone ops & 3--8 & Yes & 50 \\
L4 & Deep multi-document & ${\sim}20$ & No & 50 \\
L5 & Deep error-prone & ${\sim}20$ & Yes & 50 \\
\bottomrule
\end{tabular}
\vspace{-0.6\baselineskip}
\end{wraptable}

\textbf{Controlled document-management testbed.} We implement 21 primitive tools spanning document management, search, text editing, and media. Each run's local directory state reduces to a hash (R1, R6), while familiar, expertise-free operations compose into gold sequences of 2--20 calls (R2, R5). Text tools fail deterministically on protected image, equation, and diagram regions, forcing recovery through the corresponding media tools (R3). The base tool names are orthogonal for the capability experiment; the scaling experiment adds confusable neighboring services, making ambiguity the measured phenomenon rather than a confound (R4). Documents are natively linguistic, avoiding domain-intrinsic serialization loss at the NL delegation boundary, and the synthetic \texttt{.unidoc} format combines familiar markdown, \LaTeX, and mermaid primitives without exposing memorized workflows. Full design rationale and tool catalog are in Appendix~\ref{app:testbed}.

\subsection{Architecture Instantiation and task generation}
\label{sec:arch_instantiation}

\textbf{Architecture instantiation:} As illustrated in Figure~\ref{fig:architecture}, the client receives all 21 tool schemas and orchestrates them directly under \dte. For \aat, the client sends one complete NL request to a \texttt{document\_agent}, which handles planning and execution internally. Both architectures use the same agent loop and tool implementations without context compaction. The inner agent's system prompt carries the same operating rules as the \dte~client's, plus a role framing (Appendix~\ref{app:prompts}), and it receives the client's request in place of the original instruction. Both share the same per-tier tool-call budget, while no runs hit the cap (Appendix~\ref{app:tool_call_budget}). This transaction-style contract is compatible with tool APIs, MCP servers, and \texttt{Agent.as\_tool()} interfaces, but it is our experimental operationalization rather than a requirement of those protocols. Restricting the outer client to one call isolates the service-exposure boundary: allowing it to inspect intermediate outputs and delegate again would also measure client-side replanning, feedback handling, and additional inference. We therefore distinguish this setting from iterative client-side orchestration~\citep{wu2023autogen,fourney2024magentic,hong2024metagpt}.

\textbf{Task generation and complexity tiers:} All 250 tasks are produced by a deterministic, template-based generator (Appendix~\ref{app:task_generation}). Gold final states are computed by executing gold tool sequences on initial states using the actual tool implementations, and each task is validated by comparing a whitespace-normalized SHA-256 hash~\citep{nist2015shs} of every output document against the corresponding gold final state. Table~\ref{tab:tiers} describes the five tiers with varying tool sequence length and error density---the two cost drivers identified by Eqs.~\ref{eq:dte_cost}--\ref{eq:aat_cost}.

\subsection{Models, Matchups, and Scaling}
\label{sec:models}
\label{sec:scaling_setup}

We adopt a fixed a-priori ranking based on general model capabilities~\citep{arena2026leaderboard}---Opus 4.6 $>$ Sonnet 4.6~\citep{anthropic2026sonnet} $>$ Haiku 4.5 $>$ DeepSeek-V3.2~\citep{deepseekv32024,deepseekv322025} $>$ Qwen3 32B~\citep{qwen32025technical}\footnote{For brevity, we will refer to the Claude models by product name (Opus, Sonnet and Haiku) alone onward. We still use the full name for other models because they are only one of their families.}---established before any experiments to avoid circularity.

% Main results table
\begin{table*}[t]
\centering
\scriptsize
\setlength{\tabcolsep}{3.5pt}
\caption{\textbf{Calibrated success rates (\%) across all tiers.} L1--L3 and L4--L5 are tier-group averages. $\Delta_{\max}$ is the largest \aat~improvement over \dte~on L4--L5 for each client; bold marks the best configuration within each tier group. Strong inner models substantially narrow capability gaps across clients, with the largest gains for the weakest clients, while same-model pairings show no general architectural accuracy advantage. Inferential details are reported in Table~\ref{tab:primary_contrasts}; per-tier results appear in Appendices~\ref{app:full_results}.}
\label{tab:main_results}
\begin{tabular}{l cc cc cc c}
\toprule
& \multicolumn{2}{c}{\cellcolor{lightgray}\dte~(\%)} & \multicolumn{2}{c}{\aat{$\to$}Opus (\%)} & \multicolumn{2}{c}{\aat{$\to$}Sonnet (\%)} & \\
\cmidrule(lr){2-3} \cmidrule(lr){4-5} \cmidrule(lr){6-7}
\textbf{Client} & \cellcolor{lightgray}\textbf{L1--L3} & \cellcolor{lightgray}\textbf{L4--L5} & \textbf{L1--L3} & \textbf{L4--L5} & \textbf{L1--L3} & \textbf{L4--L5} & $\boldsymbol{\Delta_{\max}}$ \\
\midrule
Qwen3 32B   & \cellcolor{lightgray}61.6 & \cellcolor{lightgray}11.0  & 93.6 & \textbf{94.7} & \textbf{93.8} & 70.0 & \color{supported}{+83.7} \\
DeepSeek-V3.2 & \cellcolor{lightgray}78.7 & \cellcolor{lightgray}33.3 & 95.3 & \textbf{95.0} & \textbf{96.0} & 81.7 & \color{supported}{+61.7} \\
Haiku   & \cellcolor{lightgray}91.1 & \cellcolor{lightgray}47.7 & 96.2 & \textbf{93.7} & \textbf{97.1} & 77.0 & \color{supported}{+46.0} \\
Sonnet  & \cellcolor{lightgray}96.0 & \cellcolor{lightgray}83.7 & 96.7 & \textbf{93.3} & \textbf{96.9} & 77.7 & \color{supported}{+9.6} \\
Opus    & \cellcolor{lightgray}\textbf{96.7} & \cellcolor{lightgray}\textbf{96.3} & \textbf{96.7} & 95.3 & 93.6 & 78.7 & \color{notsupported}{$-$1.0} \\
\bottomrule
\end{tabular}
\end{table*}

\textbf{Tool-count scaling setup.} To test RQ2 when the number of tools and services increase, we add task-irrelevant distractors from 9 semantically related services and evaluate 21, 50, 100, and 200 total tools. \dte~exposes all tools in one list; \aat~exposes one agent-tool per service (10 services in total). Therefore, the expected task trajectory from the dataset will always invoke the document (service) agent for \aat~construct, which always sees the same 21 real tools. The distractor design removes simple shortcuts: \dte~tool names omit service prefixes and return plausible responses, while all \aat~agent-tools share the same single-parameter (NL delegation) schema. We test Opus, Sonnet, and Haiku in same-model pairings on L2 and L4, holding capability fixed while tool count varies. The 21-tool \dte~anchor was rerun with the scaling prompt and supports 21--200 inference. Full catalog, anchor details, and run breakdown are in Appendix~\ref{app:scaling}; success uses the metric in \S\ref{sec:evaluation}.

\subsection{Evaluation}
\label{sec:evaluation}

\textbf{Task success.} The primary metric is \textbf{calibrated success}: a whitespace-normalized hash comparison of the final document state against the gold state, augmented by an LLM-judge (Opus 4.6, 3-sample majority vote) that re-evaluates hash-match failures. The judge reclaims runs where the agent produced semantically correct output that was penalized by rigid formatting criteria that is due to unforeseen task-description ambiguity. This calibration is important for fair \aat~evaluation: delegation may introduce formatting divergence because a single task description (in the original input, not after delegation) may admit multiple correct final states (e.g., an inserted paragraph acceptable both with and without trailing newlines). Details and validation examples are in Appendix~\ref{app:calibration}.

\textbf{Supplementary metrics: token cost and error recovery.} We record total input and output tokens per run, broken down by agent role. For \aat, \emph{total tokens} (inner-agent trajectory + NL delegation) are compared with \dte~tokens.\footnote{We do not report latency: all models use shared cloud API endpoints, so wall-clock time reflects server-side load and throttling rather than architectural differences. Isolating \aat's extra serial call requires controlled serving infrastructure (future work).} On tasks with error triggers (L3 and L5), we report the \emph{error recovery rate}: whether the agent ultimately succeeded despite encountering tool-execution failures.

% ============================================================
% RESULTS
% ============================================================

\section{Experiments and Results}
\label{sec:results}
Each (task, configuration) pair runs 3 times (temperature 0.3), and both architectures share the same per-tier tool-call budget (Appendix \ref{app:tool_call_budget}). The full experiment spans 55 system configs $\times$ 250 tasks $\times$ 3 reps = \textbf{41,250 runs}. The primary analysis focuses on 15 practitioner-relevant configs (5 \dte~baselines and 10 \aat~configurations pairing each client with Opus or Sonnet inner---a provider deploying its strongest model, \S\ref{sec:models}). All success rates use the calibrated metric (\S\ref{sec:evaluation}).

%the hierarchical ablation over the full $5\times5$ cross-product is in Appendix~\ref{app:hierarchical}. All success rates use the calibrated metric (\S\ref{sec:evaluation}).

\textbf{Statistical methodology.} We first average the three repetitions of each task within each configuration, then compare configurations on the resulting paired task means. Primary tests for RQ1 use the directional alternative \aat~$>$ \dte~implied by the hypothesis and capability ranking fixed before the experiments; other difference tests are two-sided. We report percentage-point (pp) differences with 95\% task-bootstrap confidence intervals (20{,}000 joint resamples of tasks), alongside paired-sample Cohen's $d_z$ for continuity with prior work. Benjamini--Hochberg (BH) FDR correction~\citep{benjamini1995controlling} is applied separately within the seven primary transfer tests, and the nine exploratory scaling head-to-head tests. Equivalence claims use two one-sided tests (TOST) with an explicitly post-hoc $\pm5$pp practical margin and a stricter $\pm3$pp sensitivity check; see Appendix~\ref{app:stats}.

\subsection{\aat: Capability transfer with a model-specific delegation cost}
\label{sec:results:success}

Pairing a weaker client with a strong inner model under \aat~dramatically improves task success through capability transfer. Table~\ref{tab:main_results} presents calibrated success rates across all five tiers. With Opus (the strongest) as inner, the L4--L5 gains are enormous for weak clients: Qwen3 32B jumps from 11.0\% to 94.7\% \footnote{$+83.7$pp, 95\% task-bootstrap CI $[77.3,89.3]$.}; DeepSeek-V3.2 from 33.3\% to 95.0\%\footnote{$+61.7$pp, task-bootstrap CI $[53.3,70.0]$.}; and Haiku from 47.7\% to 93.7\%\footnote{$+46.0$pp, task-bootstrap CI $[37.7,54.3]$.}. All seven stronger-inner contrasts are BH-significant (Table~\ref{tab:primary_contrasts}).

\begin{wrapfigure}{r}{0.49\textwidth}
\vspace{-0.7\baselineskip}
\centering
\includegraphics[width=0.9\linewidth]{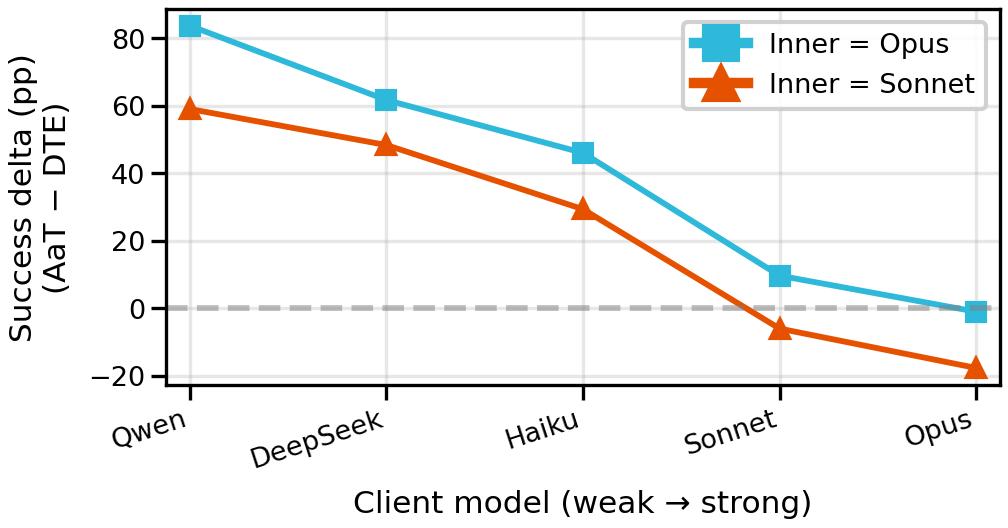}
\vspace{-0.5\baselineskip}
\caption{\textbf{Strong inner models help weaker clients most.} For L4--L5 tasks, the plot shows how much calibrated success changes when each client uses \aat~with Opus or Sonnet as the inner model instead of \dte. Clients are ordered from weaker to stronger; values above zero favor \aat. The benefit decreases as client capability rises.}
\label{fig:amplification}
\vspace{-0.5\baselineskip}
\end{wrapfigure}

On simple and moderate tasks (L1--L3), \aat~with a strong inner model drives all clients to near-ceiling performance (93--97\%), erasing the large \dte~capability gaps visible between the weaker models and Opus. At higher complexity (L4--L5), the inner model's dominance becomes apparent. With Opus as the inner model, the five observed client means lie between 93.3\% and 95.3\%, a descriptive 2.0pp spread despite their \dte~baselines spanning 11.0--96.3\%.\footnote{The 2.0pp spread is measured under the calibrated metric; under the raw hash the spread is 8.7pp, since instruction-silent formatting divergence varies with how each client phrases its delegated request (Appendix~\ref{app:calibration_sensitivity}). The capability-transfer improvements for weaker clients remain large under either metric.} The weakest clients see the largest gains, while the strongest client, Opus, loses 1.0pp, as shown in Fig.~\ref{fig:amplification}. With Sonnet as inner, performance is lower (70.0--81.7\% on L4--L5) and more client-dependent (11.7pp spread), but the inner Sonnet model still transfers substantial capability to weaker clients; also see Fig.~\ref{fig:amplification}. This is clear evidence that the inner model is the dominant performance factor in this setting.

\textbf{Same-model architectural control.} Same-model comparisons hold model capability constant, isolating the net cost of the delegation boundary. In Table~\ref{tab:main_results}'s Opus row, \aat~(Opus{$\to$}Opus) achieves 95.3\% on L4--L5 versus 96.3\% under \dte, a $-1.0$pp difference \footnote{$d_z=-0.05$; 95\% task-bootstrap CI $[-3.7,1.3]$pp. TOST supports equivalence under the post-hoc $\pm5$pp margin (90\% paired-$t$ CI $[-3.15,1.15]$pp, $p=0.001$), but narrowly not under $\pm3$pp ($p=0.063$).}. In the Sonnet row, \aat~(Sonnet{$\to$}Sonnet) reaches 77.7\% versus 83.7\% under \dte, a $-6.0$pp estimate \footnote{$d_z=-0.15$; 95\% task-bootstrap CI $[-12.7,0.7]$pp that does not establish either a two-sided difference ($p=0.080$) or $\pm5$pp equivalence ($p=0.615$).}. Thus the delegation boundary is practically small for Opus at the stated 5pp tolerance, while the Sonnet estimate is less precise and potentially larger. Appendix~\ref{app:delegation_loss} traces both gaps. The observed Opus L4 gap is concentrated in a single ambiguous formatting template on which both architectures fail \emph{stochastically}. The Sonnet gap is concentrated in one execution failure \emph{mode} of the inner agent, appending content without a separator, rather than in information lost during delegation.

% Combined with the seven positive stronger-inner contrasts, these controls support capability transfer---not an intrinsic architectural advantage---as the source of the large gains.

% \subsection{Hierarchical Inner-Agent Ablation}
% \label{sec:results:hierarchy}

% Hierarchical decomposition is not the source of \aat's benefit. With Opus as inner, \aat-flat outperforms \aat-hier by 15.0--21.3pp on L4--L5 across all five clients, while their L1--L3 performance remains comparable. Full results and metric-sensitivity analysis are in Appendix~\ref{app:hierarchical}.

\begin{figure*}[t]
\centering
\includegraphics[width=0.85\textwidth]{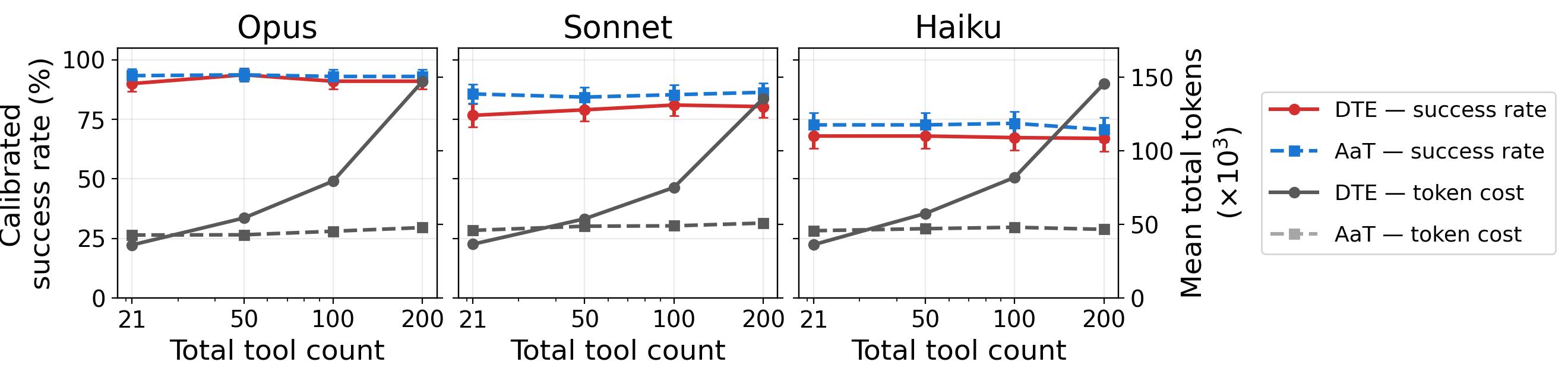}
\caption{\textbf{Tool-count scaling.} Each panel compares same-model \dte~and \aat~for one client model on L2 and L4 tasks. Colored lines show calibrated success (left axis), and gray lines show mean token use (right axis). As the number of tools grows, we detect no accuracy trend for either approach, but token use rises sharply for \dte~and changes little for \aat. The 21-tool \aat~point is shown only for reference; growth comparisons use 50--200 tools. Error bars are descriptive; statistical results are in Appendix~\ref{app:scaling}.}

\label{fig:tool_scaling}
\end{figure*}

\subsection{Delegation Fidelity by Client}
\label{app:fidelity}

The expected mechanism for capability transfer is that clients relay the task faithfully into the inner agent, so the inner agent receives essentially the original instruction. We measure this delegation fidelity directly. For every \aat~run, we log the client's transmitted request and compare it to the original task instruction via \texttt{SequenceMatcher}\citep{python_difflib} similarity; Table~\ref{tab:fidelity} reports the per-client distribution across the primary strong-inner configurations.

\begin{table}[t]
\centering
\small
\setlength{\tabcolsep}{4pt}
\begin{tabular}{lccc}
\toprule
\textbf{Client} & \textbf{Mean sim.} & \textbf{Median} & \textbf{\% identical} \\
\midrule
Qwen3 32B     & 0.99 & 1.00 & 66\% \\
DeepSeek-V3.2 & 0.95 & 1.00 & 68\% \\
Haiku         & 0.83 & 0.91 & 34\% \\
Sonnet        & 0.78 & 0.84 & 14\% \\
Opus          & 0.95 & 1.00 & 42\% \\
\bottomrule
\end{tabular}
\caption{Delegation fidelity: similarity between the client's transmitted request and the original instruction, over the primary strong-inner \aat~runs ($n \approx 1{,}500$ per client). ``\% identical'': fraction of runs where the transmitted request is byte-identical to the instruction.}
\label{tab:fidelity}
\end{table}

The two weakest clients relay near-verbatim (mean similarity 0.95--0.99, roughly two-thirds byte-identical), consistent with a simple mechanism for their large gains: the stronger inner agent receives nearly the raw task. Fidelity does not decrease monotonically with capability---Sonnet restructures the request most (mean similarity 0.78, mean length ratio 1.36, i.e.\ it tends to expand the request), and Opus relays faithfully again---more capable models does not necessarily imply more delegation fidelity. Notably, the observed transfer pattern persists with Sonnet's heavier restructuring: success under a Sonnet client still varies with the inner model's capability (\S\ref{sec:results:success}). This association suggests \aat's tolerance to moderate paraphrasing, but does not isolate fidelity as a causal mediator.

\subsection{\aat~can save tokens when the numbers of tools and services increase}
\label{sec:results:scaling}

\textbf{Recent frontier LLMs have robust tool calling performance when the number of registered tools increase.} Contrary to the reported tool-calling performance degradation as candidate pools grow in~\citet{huang2024metatool,gan2025ragmcp} and the vendor guidance placing the onset at 30--50 tools~\citep{anthropic2025advancedtools}, none of the three models shows a declining trend in \dte~tool-calling accuracy over its same-prompt 21--200 series. 

%This is an absence of a detected monotonic trend, not evidence that degradation is smaller than a pre-specified margin: for example, the DTE(Opus) L4 fitted change is $-3.0$pp with 95\% CI $[-9.1,3.6]$pp. Both architectures nevertheless remain near-perfect at distinguishing real tools from distractors at 200 tools. Full trend intervals and tool-selection results are in Appendix~\ref{app:scaling}.

\textbf{Token cost grows rapidly for \dte~and less for \aat.} Over the fully comparable 50--200 (raw) tools window, \dte's mean token cost grows $2.5$--$2.7\times$, whereas \aat~changes by $-1\%$ to $+11\%$. The saving comes from scoping the tool schema to the invoked service, not from delegation itself: \dte~retransmits the full tool schema every turn, while \aat's inner agent always sees the same 21 real tools and the client's surface grows only \emph{sub-linearly} in total tool count $N$ (the client sees $K \in \{4,8,10\}$ agent-tools as $N$ grows $\{50,100,200\}$, as grouped by de-coupled service). Exact growth rates, token breakdowns, and the cost premium at 200 tools are in Appendix~\ref{app:scaling}. Note that Fig. \ref{fig:tool_scaling} shows uncached counts; prompt caching reduces but does not remove \dte's schema-dependent growth, while context-window occupancy is unaffected (Appendix~\ref{app:caching}).

\phantomsection\label{sec:results:costs}
\textbf{Fixed-surface overhead and error recovery.} At 21 tools, same-model \aat~with Opus or Sonnet stays within $\sim$0--15\% of \dte's token cost on L1--L3 but adds $\sim$7--19\% on L4 and $\sim$23--27\% on L5. Client delegation accounts for only about 5\% of total \aat~tokens on L4--L5, so the relay itself explains only part of this overhead; the rest comes from inner-agent trajectories that are longer than the corresponding \dte~trajectories. Error recovery follows the same capability-transfer pattern as success, where the weakest agents benefit the most from delegating the task to a strong inner service agent. Full results are in Appendices~\ref{app:tokens} and~\ref{app:errors}.

% ============================================================
% DISCUSSION AND CONCLUSION
% ============================================================
\section{Discussion and Conclusion}
\label{sec:conclusion}

\textbf{Limitations.}
Our controlled testbed covers one document-management domain, synthetic in its file format but built from ordinary editing operations, so the quantitative results may not generalize to other tool surfaces, failure modes, or production workloads; replication in other domains is complementary future work. The single-call design restricts our conclusions to service-local requests that can be specified upfront; iterative or cross-service orchestration may have different accuracy and cost tradeoffs. The scaling study covers only the routing step of a multi-service setting, where the client selected the correct service in every run. The tool count scaling study covers three Claude models and at most 200 tools, and its intervals permit moderate accuracy changes, so it does not establish non-degradation. We also do not evaluate client-side tool scoping such as tool retrieval or on-demand loading: the token comparison is between \dte~exposing the full catalog and \aat. Finally, Sonnet did not consistently follow the intended single-call protocol in the scaling study - although this has no impact on demonstrating capability transfer, strict token estimates for single-call Sonnet regime will require a hard-enforced rerun, which is minor for the content of this paper.

\textbf{Implications.}
As protocols such as MCP~\citep{anthropic2024mcp} and A2A~\citep{google2025a2a} commoditize the \aat~pattern, our findings have implications for service providers (e.g., Software-as-a-Service (SaaS) companies) deciding how to expose tool-rich services to their customers' agents, and for researchers evaluating multi-agent systems.

\emph{First, for service providers, wrapping a strong agent as a tool sells capability access, not an intrinsic architectural accuracy advantage.} \aat's large gains arise predominantly from capability transfer: the service quality a client receives is set largely by the provider's inner model rather than by the client's own model. A provider that serves its most capable model and agent harness behind \aat~therefore offers its customers a service quality largely independent of the model they run. The delegation boundary is not free for every model, however (\S\ref{sec:results:success}), so providers should measure its cost for their own inner agent rather than assume that delegation is lossless.

\emph{Second, \aat~localizes the tool schema on the provider side.} On a small catalog, the extra inference layer is pure token overhead. As clients register more services, however, \aat~shields them from primitive tool-schema growth, because the inner agent's tool surface is decoupled from how many other services the client exposes. Clients could in principle scope their tool surface themselves, e.g., through tool retrieval, but a provider can neither assume that its clients do so nor control how well it works; \aat~delivers the scoping on the provider side regardless of the client's sophistication. This saving differs in kind from client-side orchestration: \citet{jwalapuram2026illusion} show that blindly adding topology on the client side contributes deliberation without improving accuracy, inflating total cost by up to 10$\times$. Unnecessary client orchestration can thus waste compute, whereas provider-side schema localization can save it.

\emph{Third, for researchers evaluating multi-agent systems, reported gains should be decomposed with same-model controls.} When the components of a multi-agent system run models of different capability, capability transfer between them can be mistaken for an architectural benefit; same-model controls such as our matchup classification separate the two.

\textbf{Future work.} Because service quality under \aat~is set largely by the inner model, our results raise two questions that we do not test: whether a smaller model post-trained for a single service can match or exceed general-purpose frontier models as an inner agent at lower cost, and whether delegation fidelity is worth optimizing as a training objective for client models.

\newpage
\section{AI use statement}
\textbf{Paper polishing.} AI was used to help polish the paper writing. However, all contents are proof read by human authors.

\textbf{Related work retrieval.} AI (deep search) was used to help source related works. However, all comments on the mentioned related works are manually checked.

\textbf{Research idea and execution.} AI was used to collaborate with the authors in articulating research ideas and implementing experiment code. During this process, AI is always an executor of the human authors input. No AutoResearch\citep{kong2026ai} style practice has been exercised for this paper.

\textbf{Synthetic dataset generation.} As part of the code instrumentation, the synthetic dataset is completely generated by AI with human verification.

\section{Reproducibility statement}
Our study requires no model training or local accelerator compute: every agent is an off-the-shelf model queried through a commercial inference API, so the experiments can be reproduced with API access alone. The testbed, its 21 primitive tools, and the full tool catalog are specified in \S\ref{sec:benchmark} and Appendix~\ref{app:testbed}. All 250 tasks are produced by a deterministic template-based generator with a fixed random seed (seed=42; Appendix~\ref{app:task_generation}); gold final states are obtained by executing the gold tool sequences with the same tool implementations the agents use, and each task is validated by hash comparison against its gold state. Every run executes in an isolated sandbox reset to the task's initial state, so the environment itself is deterministic. The client and inner-agent system prompts, the single-call delegation protocol, turn limits, and per-tier tool-call budgets are given in Appendix~\ref{app:tool_call_budget} and the subsection that follows it, and the distractor-service catalog for the scaling experiment in Appendix~\ref{app:scaling}. Each (task, configuration) pair is run three times at temperature 0.3 (\S\ref{sec:results}). The calibrated success metric, including the LLM-judge rubric and 3-sample majority vote, is described in \S\ref{sec:evaluation} and Appendix~\ref{app:calibration}, with a sensitivity analysis against purely deterministic metrics in Appendix~\ref{app:calibration_sensitivity}; all statistical procedures (task-level pairing, bootstrap resampling, BH correction, and TOST margins) are detailed in Appendix~\ref{app:stats}. Upon publication, we will release under a license permitting research use the complete source code (testbed, tools, architectures, experiment runner, and analysis scripts), the task generator and generated tasks, and the raw per-run results, including full conversation traces, final document states, and LLM-judge verdicts, so that every reported number can be recomputed without re-querying the models. Residual variation stems from provider-side sampling and possible model-version updates, which we mitigate with repeated runs and task-level confidence intervals.

\newpage
\bibliography{iclr2027_conference}

@inproceedings{shen2023hugginggpt,
  title={HuggingGPT: solving AI tasks with chatgpt and its friends in hugging face},
  author={Shen, Yongliang and Song, Kaitao and Tan, Xu and Li, Dongsheng and Lu, Weiming and Zhuang, Yueting},
  booktitle={Proceedings of the 37th International Conference on Neural Information Processing Systems},
  pages={38154--38180},
  year={2023}
}

@article{fourney2024magentic,
  title={Magentic-One: A Generalist Multi-Agent System for Solving Complex Tasks},
  author={Fourney, Adam and Bansal, Gagan and Mozannar, Hussein and Tan, Cheng and Salinas, Eduardo and Zhu, Erkang and Niedtner, Friederike and Proebsting, Grace and Bassman, Griffin and Gerrits, Jack and Alber, Jacob and Chang, Peter and Loynd, Ricky and West, Robert and Dibia, Victor and Awadallah, Ahmed and Kamar, Ece and Hosn, Rafah and Amershi, Saleema},
  journal={arXiv preprint arXiv:2411.04468},
  year={2024}
}

@inproceedings{wu2023autogen,
  title={{AutoGen}: Enabling Next-Gen {LLM} Applications via Multi-Agent Conversations},
  author={Wu, Qingyun and Bansal, Gagan and Zhang, Jieyu and Wu, Yiran and Li, Beibin and Zhu, Erkang and Jiang, Li and Zhang, Xiaoyun and Zhang, Shaokun and Liu, Jiale and others},
  booktitle={First Conference on Language Modeling},
  year={2024}
}

@inproceedings{hong2024metagpt,
  title={MetaGPT: Meta programming for a multi-agent collaborative framework},
  author={Hong, Sirui and Zhuge, Mingchen and Chen, Jonathan and Zheng, Xiawu and Cheng, Yuheng and Wang, Jinlin and Zhang, Ceyao and Yau, Steven and Lin, Zijuan and Zhou, Liyang and others},
  booktitle={International Conference on Learning Representations},
  volume={2024},
  pages={23247--23275},
  year={2024}
}

@inproceedings{qian2024chatdev,
  title={Chatdev: Communicative agents for software development},
  author={Qian, Chen and Liu, Wei and Liu, Hongzhang and Chen, Nuo and Dang, Yufan and Li, Jiahao and Yang, Cheng and Chen, Weize and Su, Yusheng and Cong, Xin and others},
  booktitle={Proceedings of the 62nd annual meeting of the association for computational linguistics (volume 1: Long papers)},
  pages={15174--15186},
  year={2024}
}

@inproceedings{
    mast2025,
    title={Why Do Multi-Agent {LLM} Systems Fail?},
    author={Mert Cemri and Melissa Z Pan and Shuyi Yang and Lakshya A Agrawal and Bhavya Chopra and Rishabh Tiwari and Kurt Keutzer and Aditya Parameswaran and Dan Klein and Kannan Ramchandran and Matei Zaharia and Joseph E. Gonzalez and Ion Stoica},
    booktitle={The Thirty-ninth Annual Conference on Neural Information Processing Systems Datasets and Benchmarks Track},
    year={2025},
    url={https://openreview.net/forum?id=fAjbYBmonr}
}

@article{google2025scaling,
  title={Towards a Science of Scaling Agent Systems},
  author={Kim, Yubin and Gu, Ken and Park, Chanwoo and Park, Chunjong and Schmidgall, Samuel and Heydari, A. Ali and Yan, Yao and Zhang, Zhihan and Zhuang, Yuchen and Liu, Yun and Malhotra, Mark and Liang, Paul Pu and Park, Hae Won and Yang, Yuzhe and Xu, Xuhai and Du, Yilun and Patel, Shwetak and Althoff, Tim and McDuff, Daniel and Liu, Xin},
  journal={arXiv preprint arXiv:2512.08296},
  year={2025}
}

@inproceedings{aorchestra2026,
  title={Aorchestra: Automating sub-agent creation for agentic orchestration},
  author={Ruan, Jianhao and Xu, Zhihao and Peng, Yiran and Ren, Fashen and Yu, Zhaoyang and Liang, Xinbing and Xiang, Jinyu and Chen, Yongru and Liu, Bang and Wu, Chenglin and others},
  booktitle={Forty-third International Conference on Machine Learning},
  year={2026}
}

@article{yu2026infobottleneck,
  title={When Do Multi-Agent Systems Help? An Information Bottleneck Perspective},
  author={Yu, Wendi and Zhou, Lianhao and Dong, Xiangjue and Barath, Sai Sudarshan and Staunton, Declan and Yoon, Byung-Jun and Qian, Xiaoning and Caverlee, James and Ji, Shuiwang},
  journal={arXiv preprint arXiv:2607.16133},
  year={2026}
}

@article{tran2026singleagent,
  title={Single-Agent {LLM}s Outperform Multi-Agent Systems on Multi-Hop Reasoning Under Equal Thinking Token Budgets},
  author={Tran, Dat and Kiela, Douwe},
  journal={arXiv preprint arXiv:2604.02460},
  year={2026}
}

@article{schick2023toolformer,
  title={Toolformer: Language models can teach themselves to use tools},
  author={Schick, Timo and Dwivedi-Yu, Jane and Dess{\`\i}, Roberto and Raileanu, Roberta and Lomeli, Maria and Hambro, Eric and Zettlemoyer, Luke and Cancedda, Nicola and Scialom, Thomas},
  journal={Advances in neural information processing systems},
  volume={36},
  pages={68539--68551},
  year={2023}
}

@inproceedings{yao2023react,
  title={React: Synergizing reasoning and acting in language models},
  author={Yao, Shunyu and Zhao, Jeffrey and Yu, Dian and Shafran, Izhak and Narasimhan, Karthik R and Cao, Yuan},
  booktitle={NeurIPS 2022 Foundation Models for Decision Making Workshop},
  year={2022}
}

@article{patil2024gorilla,
  title={Gorilla: Large language model connected with massive apis},
  author={Patil, Shishir G and Zhang, Tianjun and Wang, Xin and Gonzalez, Joseph E},
  journal={Advances in Neural Information Processing Systems},
  volume={37},
  pages={126544--126565},
  year={2024}
}

@inproceedings{qin2023toolllm,
  title={Toolllm: Facilitating large language models to master 16000+ real-world apis},
  author={Qin, Yujia and Liang, Shihao and Ye, Yining and Zhu, Kunlun and Yan, Lan and Lu, Yaxi and Lin, Yankai and Cong, Xin and Tang, Xiangru and Qian, Bill and others},
  booktitle={The twelfth international conference on learning representations},
  year={2023}
}

@inproceedings{patil2025berkeley,
  title={The berkeley function calling leaderboard (bfcl): From tool use to agentic evaluation of large language models},
  author={Patil, Shishir G and Mao, Huanzhi and Yan, Fanjia and Ji, Charlie Cheng-Jie and Suresh, Vishnu and Stoica, Ion and Gonzalez, Joseph E},
  booktitle={Forty-second International Conference on Machine Learning},
  year={2025}
}

@inproceedings{huang2024metatool,
  title={Metatool benchmark for large language models: Deciding whether to use tools and which to use},
  author={Huang, Yue and Shi, Jiawen and Li, Yuan and Fan, Chenrui and Wu, Siyuan and Zhang, Qihui and Liu, Yixin and Zhou, Pan and Wan, Yao and Gong, Neil and others},
  booktitle={International Conference on Learning Representations},
  volume={2024},
  pages={42978--43007},
  year={2024}
}

@article{gan2025ragmcp,
  title={Rag-mcp: Mitigating prompt bloat in llm tool selection via retrieval-augmented generation},
  author={Gan, Tiantian and Sun, Qiyao},
  journal={arXiv preprint arXiv:2505.03275},
  year={2025}
}

@inproceedings{paramanayakam2025less,
  title={Less is more: Optimizing function calling for llm execution on edge devices},
  author={Paramanayakam, Varatheepan and Karatzas, Andreas and Anagnostopoulos, Iraklis and Stamoulis, Dimitrios},
  booktitle={2025 Design, Automation \& Test in Europe Conference (DATE)},
  pages={1--7},
  year={2025},
  organization={IEEE}
}

@article{anthropic2025advancedtools,
  title={Introducing Advanced Tool Use on the {Claude} Developer Platform},
  author={{Anthropic}},
  year={2025},
  note={Engineering Blog, November 2025, \url{https://www.anthropic.com/engineering/advanced-tool-use}; accompanying Tool Search documentation, \url{https://platform.claude.com/docs/en/agents-and-tools/tool-use/tool-search-tool}}
}

@article{openai2025functioncalling,
  title={Function Calling Guide},
  author={{OpenAI}},
  year={2025},
  note={Developer documentation, \url{https://platform.openai.com/docs/guides/function-calling}, accessed July 2026}
}

@article{liang2024taskmatrix,
  title={Taskmatrix. ai: Completing tasks by connecting foundation models with millions of apis},
  author={Liang, Yaobo and Wu, Chenfei and Song, Ting and Wu, Wenshan and Xia, Yan and Liu, Yu and Ou, Yang and Lu, Shuai and Ji, Lei and Mao, Shaoguang and others},
  journal={Intelligent Computing},
  volume={3},
  pages={0063},
  year={2024},
  publisher={AAAS}
}

@article{lu2023chameleon,
  title={Chameleon: Plug-and-play compositional reasoning with large language models},
  author={Lu, Pan and Peng, Baolin and Cheng, Hao and Galley, Michel and Chang, Kai-Wei and Wu, Ying Nian and Zhu, Song-Chun and Gao, Jianfeng},
  journal={Advances in Neural Information Processing Systems},
  volume={36},
  pages={43447--43478},
  year={2023}
}

@article{anthropic2024mcp,
  title={Model Context Protocol},
  author={{Anthropic}},
  year={2024},
  note={\url{https://modelcontextprotocol.io}}
}

@article{google2025a2a,
  title={{Agent2Agent (A2A)} Protocol},
  author={{Google}},
  year={2025},
  note={Originated by Google; now governed by the Linux Foundation, \url{https://a2a-protocol.org}}
}

@inproceedings{ong2024routellm,
  title={RouteLLM: Learning to Route LLMs from Preference Data},
  author={Ong, Isaac and Almahairi, Amjad and Wu, Vincent and Chiang, Wei-Lin and Wu, Tianhao and Gonzalez, Joseph E and Kadous, M Waleed and Stoica, Ion},
  booktitle={The Thirteenth International Conference on Learning Representations}
}

@article{moslem2026survey,
  title={Dynamic Model Routing and Cascading for Efficient {LLM} Inference: A Survey},
  author={Moslem, Yasmin and Kelleher, John D.},
  journal={arXiv preprint arXiv:2603.04445},
  year={2026}
}

@article{cognition2025dont,
  title={Don't Build Multi-Agents},
  author={{Cognition AI}},
  year={2025},
  note={Blog post, June 2025}
}

@article{openai2025agents,
  title={{OpenAI Agents SDK}},
  author={{OpenAI}},
  year={2025},
  note={\url{https://github.com/openai/openai-agents-python}}
}

@article{arena2026leaderboard,
  title={{Arena Leaderboard}},
  author={{Arena Intelligence}},
  year={2026},
  note={\url{https://arena.ai/leaderboard/text}}
}

@article{anthropic2026sonnet,
  title={{Introducing Claude Sonnet 4.6}},
  author={{Anthropic}},
  year={2026},
  note={https://www.anthropic.com/news/claude-sonnet-4-6}
}

@article{aws2025agents,
  title={{Strands Agents SDK}},
  author={{Strands Agents}},
  year={2025},
  note={\url{https://github.com/strands-agents/harness-sdk}}
}

@article{google2025adk,
  title={{Google Agent Development Kit}},
  author={{Google}},
  year={2025},
  note={\url{https://adk.dev}}
}

@article{zaharia2024compound,
  title={The Shift from Models to Compound {AI} Systems},
  author={Zaharia, Matei and Khattab, Omar and Chen, Lingjiao and Davis, Jared Quincy and Miller, Heather and Potts, Christopher and Zou, James and Carbin, Michael and Frankle, Jonathan and Rao, Naveen and Ghodsi, Ali},
  journal={Berkeley AI Research Blog},
  year={2024}
}

@article{tran2025survey,
  title={Multi-Agent Collaboration Mechanisms: A Survey of {LLM}s},
  author={Tran, Khanh-Tung and Dao, Dung and Nguyen, Minh-Duong and Pham, Quoc-Viet and O'Sullivan, Barry and Nguyen, Hoang D.},
  journal={arXiv preprint arXiv:2501.06322},
  year={2025}
}

@article{guo2024survey,
  title={Large Language Model Based Multi-Agents: A Survey of Progress and Challenges},
  author={Guo, Taicheng and Chen, Xiuying and Wang, Yaqi and Chang, Ruidi and Pei, Shichao and Chawla, Nitesh V and Wiest, Olaf and Zhang, Xiangliang},
  journal={Proceedings of the Thirty-Third International Joint Conference on Artificial Intelligence},
  year={2024}
}

@article{benjamini1995controlling,
  title={Controlling the false discovery rate: a practical and powerful approach to multiple testing},
  author={Benjamini, Yoav and Hochberg, Yosef},
  journal={Journal of the Royal statistical society: series B (Methodological)},
  volume={57},
  number={1},
  pages={289--300},
  year={1995},
  publisher={Wiley Online Library}
}

@article{deepseekv32024,
  title={DeepSeek-V3 Technical Report},
  author={DeepSeek-AI and Liu, A. and Feng, B. and Xue, B. and Wang, B. and Wu, B. and Lu, C. and Zhao, C. and Deng, C. and Zhang, C. and others},
  journal={arXiv preprint arXiv:2412.19437},
  year={2024}
}

@article{deepseekv322025,
  title={{DeepSeek-V3.2}: Pushing the Frontier of Open Large Language Models},
  author={DeepSeek-AI and Liu, Aixin and Mei, Aoxue and Lin, Bangcai and Xue, Bing and others},
  journal={arXiv preprint arXiv:2512.02556},
  year={2025}
}

@article{qwen32025technical,
  title={Qwen3 Technical Report},
  author={Yang, An and Li, Anfeng and Yang, Baosong and Zhang, Beichen and Hui, Binyuan and Zheng, Bo and Yu, Bowen and Gao, Chang and Huang, Chengen and Lv, Chenxu and Zheng, Chujie and Liu, Dayiheng and Zhou, Fan and Huang, Fei and Hu, Feng and others},
  journal={arXiv preprint arXiv:2505.09388},
  year={2025}
}

@article{peng2025unidoc,
  title={Unidoc-bench: A unified benchmark for document-centric multimodal rag},
  author={Peng, Xiangyu and Qin, Can and Chen, Zeyuan and Xu, Ran and Xiong, Caiming and Wu, Chien-Sheng},
  journal={arXiv preprint arXiv:2510.03663},
  year={2025}
}

@article{jwalapuram2026illusion,
  title={The Illusion of Multi-Agent Advantage},
  author={Jwalapuram, Prathyusha and Lin, Hehai and Li, Chuyuan and Jiao, Fangkai and Wang, Sudong and Ming, Yifei and Ke, Zixuan and Qin, Chengwei and Carenini, Giuseppe and Joty, Shafiq},
  journal={arXiv preprint arXiv:2606.13003},
  year={2026}
}

@article{yao2024taubench,
  title={$\tau$-bench: A Benchmark for Tool-Agent-User Interaction in Real-World Domains},
  author={Yao, Shunyu and Shinn, Noah and Razavi, Pedram and Narasimhan, Karthik},
  journal={arXiv preprint arXiv:2406.12045},
  year={2024}
}

@inproceedings{zhou2024webarena,
  title={WebArena: A Realistic Web Environment for Building Autonomous Agents},
  author={Zhou, Shuyan and Xu, Frank F and Zhu, Hao and Zhou, Xuhui and Lo, Robert and Sridhar, Abishek and Cheng, Xianyi and Ou, Tianyue and Bisk, Yonatan and Fried, Daniel and Alon, Uri and Neubig, Graham},
  booktitle={The Twelfth International Conference on Learning Representations},
  year={2024}
}

@inproceedings{jimenez2024swebench,
  title={SWE-bench: Can Language Models Resolve Real-World GitHub Issues?},
  author={Jimenez, Carlos E and Yang, John and Wettig, Alexander and Yao, Shunyu and Pei, Kexin and Press, Ofir and Narasimhan, Karthik},
  booktitle={The Twelfth International Conference on Learning Representations},
  year={2024}
}

@techreport{nist2015shs,
author      = {{National Institute of Standards and Technology}},
title       = {Secure Hash Standard ({SHS})},
institution = {U.S. Department of Commerce},
number      = {FIPS PUB 180-4},
year        = {2015},
doi         = {10.6028/NIST.FIPS.180-4},
url         = {https://doi.org/10.6028/NIST.FIPS.180-4}
}

@misc{playwright_mcp_2025,
  author       = {{Microsoft}},
  title        = {Playwright {MCP}: {M}odel {C}ontext {P}rotocol Server for Browser Automation},
  year         = {2025},
  publisher    = {GitHub},
  journal      = {GitHub repository},
  howpublished = {\url{https://github.com/microsoft/playwright-mcp}},
  note         = {Accessed: 2026-09-15}
}

@software{browser_use2024,
  author    = {Müller, Magnus and Žunič, Gregor},
  title     = {Browser Use: Enable AI to control your browser},
  year      = {2024},
  publisher = {GitHub},
  url       = {https://github.com/browser-use/browser-use}
}

@misc{google2025subagents,
  author       = {Chandrashekhar, Dharini},
  title        = {{ADK} Architecture: When to Use Sub-Agents versus Agents as Tools},
  year         = {2025},
  month        = nov,
  howpublished = {Google Cloud Blog, \url{https://cloud.google.com/blog/topics/developers-practitioners/where-to-use-sub-agents-versus-agents-as-tools}},
  note         = {Accessed: 2026-12-01}
}

@misc{python_difflib,
  author       = {{Python Software Foundation}},
  title        = {difflib --- Helpers for Computing Deltas},
  howpublished = {Python 3 Standard Library documentation, \url{https://docs.python.org/3/library/difflib.html}},
  note         = {Accessed: 2026-12-02}
}

@article{kong2026ai,
  title={AI for auto-research: Roadmap \& user guide},
  author={Kong, Lingdong and Sun, Xian and Chow, Wei and Li, Linfeng and Lin, Kevin Qinghong and Zhang, Xuan Billy and Wang, Song and Li, Rong and Wu, Qing and Gao, Wei and others},
  journal={arXiv preprint arXiv:2605.18661},
  year={2026}
}
\bibliographystyle{iclr2027_conference}

% ============================================================
% APPENDIX
% ============================================================
\clearpage
\appendix
\section{Experimental Testbed Details}
\label{app:testbed}

\subsection{Derivation of the Domain Requirements}
\label{app:requirements}

Table~\ref{tab:requirements} restates the six requirements of \S\ref{sec:benchmark} alongside the research question each serves and the candidate domains each excludes. The exclusion column is the operative one: a requirement that rules nothing out does not constrain the design.

\begin{table}[h]
\centering
\small
\setlength{\tabcolsep}{4pt}
\begin{tabular}{@{}l p{3.9cm} l p{5.0cm}@{}}
\toprule
& \textbf{Requirement} & \textbf{Serves} & \textbf{What it rules out} \\
\midrule
R1 & Outcome read off persistent state, deterministic and architecture-neutral & RQ1, RQ2 & Open-ended QA and reasoning (success lives in answer text); live environments (nondeterministic); designs where an LLM judge is the primary rather than corrective signal \\
\addlinespace
R2 & Depth controllable over 2--20 calls; steps expertise-free and fully specified & RQ1, RQ2 & Repository-level code tasks and other domains where per-step reasoning dominates, confounding capability transfer with domain knowledge; open-ended generation, where a strong model bypasses the tools entirely \\
\addlinespace
R3 & Errors injectable, non-fatal, rate-controlled, recoverable via an alternative tool & RQ1 & Transient API failures and rate limits (rate not controllable); hallucination-induced errors (not injectable) \\
\addlinespace
R4 & Clean orthogonal surface by default; extensible into a catalog of confusable neighbouring services & RQ1, RQ2 & Domains without plausible service neighbours (distractors degenerate into strawmen); fixed-toolset benchmarks that cannot be grown \\
\addlinespace
R5 & Difficulty placeable so client \dte~performance spans the ladder without floor or ceiling effects & RQ1 & Domains saturated by frontier models, or intractable for small ones \\
\addlinespace
R6 & Zero per-step environment cost, no network dependence, exact resettability & feasibility & Paid external services, browser automation, or per-run container orchestration at $4.8 \times 10^4$ runs \\
\bottomrule
\end{tabular}
\caption{The six domain requirements derived from RQ1--RQ2 (\S\ref{sec:benchmark}), with the design space each excludes.}
\label{tab:requirements}
\end{table}

\textbf{A secondary consideration.} Beyond R1--R6, one property influenced the choice without being strictly necessary: \aat's interface is a single NL request $\that(q) \to r$, so the domain should be natively describable in language. A domain whose tasks resist serialization---large numeric tables, precise geometry---would register a domain-intrinsic serialization artifact as a delegation cost, contaminating the same-model comparison that RQ1 depends on. Documents are natively linguistic, so the boundary we measure is the architecture's. The cross-family fairness argument for \texttt{.unidoc} (unmemorized, but built from familiar primitives) is given in \S\ref{sec:benchmark}.

\textbf{Why not an existing benchmark.} Several mature tool-use benchmarks satisfy subsets of R1--R6, but none satisfies them jointly:
\begin{itemize}
    \item \textbf{BFCL}~\citep{patil2025berkeley} and \textbf{ToolLLM/ToolBench}~\citep{qin2023toolllm} score tool selection against reference calls over short horizons, with no persistent verifiable end state (R1) and no depth control into the 20-call regime (R2). They also have no provider-side variant: the tool set cannot be wrapped behind an agent and re-scored.
    \item \textbf{$\tau$-bench}~\citep{yao2024taubench} comes closest, pairing verifiable database state with multi-step tool use under a policy. But difficulty is substantially carried by a simulated-user LLM whose stochasticity would sit directly atop the delegation boundary we are trying to isolate (R1), and its tool surface is small and fixed (R4).
    \item \textbf{Web and OS agent environments} such as WebArena~\citep{zhou2024webarena} violate R1 through environment nondeterminism and R6 through per-run cost, and typically verify success with task-specific heuristics.
    \item \textbf{Repository-level code benchmarks} such as SWE-bench~\citep{jimenez2024swebench} satisfy R1 via test execution, but not R2: depth is not a controlled variable, the tool surface is small, and per-step difficulty is code reasoning---precisely the confound that would render RQ1 tautological (a stronger inner model would win by knowing more, not by planning better).
\end{itemize}
Constructing a testbed is therefore a consequence of the requirements rather than a preference. The cost is external validity, which we address in two ways: the tool-count scaling experiment (\S\ref{sec:scaling_setup}) reintroduces the production-scale ambiguity the main design controls away, and we note in \S\ref{sec:conclusion} that single-domain coverage remains a limitation.

\subsection{Tool Catalog}
Table~\ref{tab:tool_catalog} lists the 21 primitive tools organized by category. Protected regions (images, equations, mermaid diagrams) enforce hard constraints: text-editing tools that attempt to partially modify a protected region return a \texttt{protected\_region\_violation} error, requiring the agent to use the appropriate media tool instead.

% Table~\ref{tab:tool_catalog} lists the 21 primitive tools organized by category. Under the flat \aat~architecture used in the primary analysis, the inner agent receives all 21 tools directly. Under the hierarchical variant (Appendix~\ref{app:hierarchical}), document management and RAG search tools (7 total) are assigned to the master agent, while text editing, within-document search, and media tools (14 total) are assigned to ephemeral sub-agents. Protected regions (images, equations, mermaid diagrams) enforce hard constraints: text-editing tools that attempt to partially modify a protected region return a \texttt{protected\_region\_violation} error, requiring the agent to use the appropriate media tool instead.

\begin{table}[t]
\centering
\scriptsize
\setlength{\tabcolsep}{2pt}
\begin{tabular}{llp{3.2cm}}
\toprule
\textbf{Category} & \textbf{Tool} & \textbf{Description} \\
\midrule
\multirow{6}{*}{\rotatebox{90}{Doc Mgmt}} & \texttt{create\_doc} & Create new document\\
& \texttt{read\_doc} & Read full content\\
& \texttt{remove\_doc} & Delete document\\
& \texttt{rename\_doc} & Rename document\\
& \texttt{duplicate\_doc} & Copy document\\
& \texttt{list\_docs} & List all documents\\
\midrule
\multirow{4}{*}{\rotatebox{90}{Search}} & \texttt{search\_rag} & RAG semantic search\\
& \texttt{search\_exact} & Exact string match\\
& \texttt{search\_semantic} & Semantic similarity\\
& \texttt{search\_regex} & Regex pattern search\\
\midrule
\multirow{6}{*}{\rotatebox{90}{Text Edit}} & \texttt{copy\_text} & Copy text range\\
& \texttt{cut\_text} & Cut text range\\
& \texttt{insert\_text} & Insert at position\\
& \texttt{remove\_text} & Remove by pattern\\
& \texttt{replace\_text} & Replace by pattern\\
& \texttt{read\_range} & Read line range\\
\midrule
\multirow{5}{*}{\rotatebox{90}{Media}} & \texttt{insert\_image} & Insert image\\
& \texttt{insert\_equation} & Insert equation block\\
& \texttt{insert\_mermaid} & Insert mermaid diagram\\
& \texttt{remove\_media} & Remove media block\\
& \texttt{list\_media} & List media blocks\\
\bottomrule
\end{tabular}
\caption{Complete tool catalog (21 tools).}
\label{tab:tool_catalog}
\end{table}

\subsection{Task Generation}
\label{app:task_generation}

All 250 tasks (50 per tier) are generated deterministically using a template-based generator with a fixed random seed (seed=42). Each tier defines a set of parameterized \emph{template functions}. A template function specifies: (1)~a structural pattern (which tool sequence to use and how many documents are involved), (2)~a set of \emph{slot pools} from which concrete values are sampled (names, topics, equations, diagram types, document names), and (3)~a parameterized instruction string and gold tool sequence whose slots are filled from the sampled values. The generator instantiates each template function $n$ times, sampling different slot values each time to produce distinct tasks sharing the same structural pattern.

\textbf{Template mechanism.} As a concrete example, the \texttt{search\_replace} template for L1 operates as follows. It samples a document name (\texttt{doc}) from a pool of 8, an old name (\texttt{old}) and new name (\texttt{new}) from a pool of 20, then constructs:
\begin{itemize}
    \item \textbf{Initial content:} \texttt{``\# Report\textbackslash n\{old\} led the review.\textbackslash nThe \{old\} team performed well.''}
    \item \textbf{Instruction:} \texttt{``Find the first occurrence of `\{old\}' in \{doc\} and replace it with `\{new\}'\,''}
    \item \textbf{Gold sequence:} \texttt{search\_exact}(\texttt{doc}, \texttt{old}) $\to$ \texttt{replace\_text}(\texttt{doc}, \texttt{old}, \texttt{new})
\end{itemize}
L1 uses 12 such templates (covering all tool pairings); L4--L5 templates chain 18--20 tool calls across 3--4 documents using the same slot-filling mechanism. The gold final state is computed by executing the gold sequence against the initial state using the actual tool implementations, and each task is validated by hash match against the stored gold state.

\textbf{Disambiguation.} Task instructions are written to maximally eliminate evaluation ambiguity. Operations that admit alternative interpretations---such as whether \texttt{replace\_text} should apply to the first occurrence or all occurrences---are disambiguated explicitly (e.g., ``replace the \emph{first} occurrence of X'' vs.\ ``replace \emph{all} occurrences of X''). All inserted content (text, captions, equations, diagrams) is specified verbatim, leaving little room for the agent to improvise. However, this practice cannot rule out the fact that certain instructions may have multiple valid tool call sequences, e.g., \texttt{replace\_text} can be equivalently interpreted as \texttt{remove\_text} followed by \texttt{insert\_text}.

\paragraph{Example task (L3).} The following illustrates an error-trigger task. The initial document \texttt{notes.unidoc}\footnote{The name \texttt{UniDoc} \citep{peng2025unidoc} pre-exists, and is beyond our knowledge when we conducted the experiments of this paper. Therefore, \texttt{.unidoc} in this paper refers to the file extension we used in our synthetic document management system, and is not related to \citep{peng2025unidoc} by any means.} contains:

\begin{small}
\begin{verbatim}
# Alice's Formula
Alice discovered:
$$
\int_0^1 x^2 \, dx = \frac{1}{3}
$$
This was groundbreaking.
\end{verbatim}
\end{small}

\noindent\textbf{Instruction:} ``In notes.unidoc, change the equation to \texttt{e\^{}\{i\textbackslash pi\} + 1 = 0} and replace all occurrences of `Alice' with `Jack'.''

The gold tool sequence requires 5 steps: (1)~\texttt{read\_document} to inspect the content, (2)~\texttt{list\_media} to identify the protected equation region, (3)~\texttt{remove\_media} to delete the existing equation block, (4)~\texttt{insert\_equation} to insert the new equation at the same position, and (5)~\texttt{replace\_text} with \texttt{replace\_all=true} for the name substitution. The error trigger arises because a na\"ive agent may attempt to use \texttt{replace\_text} directly on the equation content, which will fail with a \texttt{protected\_region\_violation}---the agent must then recover by using the media tools instead. L4--L5 tasks follow the same structure but chain 18--20 tool calls across multiple documents.

\subsection{Tool-Call Budgets}
\label{app:tool_call_budget}
Both architectures share the same per-tier tool-call budget, which limits the maximum number of primitive tool calls per run. Budgets scale with task complexity to accommodate error recovery:
\begin{center}
\small
\begin{tabular}{lccccc}
\toprule
\textbf{Tier} & L1 & L2 & L3 & L4 & L5 \\
\midrule
\textbf{Budget} & 20 & 30 & 30 & 60 & 70 \\
\bottomrule
\end{tabular}
\end{center}
For \aat, only primitive tool calls by the inner agent count toward the budget; the client's \texttt{document\_agent} wrapper call is exempt.

\textbf{The budget never runs over.} On L4--L5, no run of \dte~or same-model \aat~with Opus or Sonnet reaches the cap: the largest run uses 42 primitive calls against budgets of 60--70. Both architectures execute the same median number of primitive calls (22 vs.\ 22 for Opus; 21 vs.\ 21 for Sonnet), so task-execution work is matched. \aat~does spend more inference: about three additional LLM calls per run (10.3 vs.\ 13.4 for Opus; 10.1 vs.\ 13.3 for Sonnet), two of which are the client's delegation and summary, and correspondingly more tokens (\S\ref{sec:results:costs}). This extra compute favors \aat, yet same-model \aat~does not outperform \dte, so the conclusion that delegation confers no intrinsic accuracy advantage is conservative with respect to compute. Capability transfer, in turn, does not depend on extra compute: \aat(Qwen3 32B{$\to$}Opus) reaches \dte(Opus)-level accuracy on L4--L5 (94.7\% vs.\ 96.3\%, equivalent within the $\pm5$pp margin; Appendix~\ref{app:stats}) with slightly fewer tokens per run (64.2K vs.\ 66.7K).

\subsection{System Prompts and Delegation Protocol}
\label{app:prompts}

Each agent role receives a distinct system prompt. Below we reproduce the client-facing prompts that define the architectural boundary between \dte~and \aat.

\paragraph{DTE client prompt.} The \dte~client receives all 21 tool schemas and the following system prompt:

\begin{quote}\scriptsize\ttfamily
You are given a task to perform on .unidoc documents. You have direct access to all document management and editing tools. Plan and execute the required operations step by step.

\textrm{[Tool categories listed: Document Management (6), Search (4), Text Editing (6), Media (5)]}

Important rules: (1)~You MUST NOT generate content or answer questions from your own knowledge. (2)~Protected regions cannot be modified by text editing tools---use media tools instead. (3)~Lines are 1-indexed; offsets are 0-indexed. (4)~First read or search, then apply changes. (5)~For multi-step tasks, execute in correct order and verify results.
\end{quote}

\paragraph{AaT client prompt.} The \aat~client receives a single \texttt{document\_agent} tool schema and the following system prompt, which enforces the single-call and delegation-fidelity constraints. The client submits a complete request, and the inner system handles all planning and execution autonomously. This transaction-style contract is compatible with production tool APIs and MCP servers, although those interfaces may also be called repeatedly. We impose one outer call to separate provider-managed service execution from multi-agent orchestration, where the client itself decomposes tasks across iterative delegations:

\begin{quote}\scriptsize\ttfamily
You are given a task to perform on .unidoc documents. You have access to a single tool called `document\_agent' that accepts natural-language requests and performs document operations on your behalf.

CRITICAL RULE: You MUST send the ENTIRE task in a SINGLE document\_agent call. Do NOT break the task into multiple calls. Include ALL operations, ALL documents, and ALL details in one request.

DELEGATION FIDELITY: Pass the user's request as faithfully as possible. Preserve all specific details exactly as stated: document names, text strings, equations, operation types, and their order. Do NOT add operations the user did not request. Do NOT omit any detail. Do NOT invent specifics (e.g., line numbers) that the user did not provide. You may lightly restructure for clarity, but the substance and wording must closely match the original request.

After the document\_agent returns its result, relay the outcome to the user. Do NOT call document\_agent again.
\end{quote}

The single-call constraint is additionally enforced by a hard turn limit of 2 (one tool call plus one summary).

\paragraph{\aat~inner-agent prompt.} The inner (document) agent receives all 21 tool schemas and a system prompt instructing it to: (1)~operate exclusively through tool calls with no self-generated content, (2)~highlight the protected-region constraint, and (3)~execute all requested operations in the correct order.

\section{Calibration Methodology for Task Success Evaluation}
\label{app:calibration}

\subsection{Calibration Pipeline}

The primary evaluation metric (\emph{calibrated success}) augments deterministic hash comparison with an LLM-judge re-evaluation of all hash-match failures. For each failing run, Claude Opus 4.6 judges whether the agent's final output satisfies the original instruction despite not matching the gold hash. Each document is judged independently with 3 samples (temperature 0.3, majority vote) under a strict rubric: the judge assesses semantic compliance with the instruction, not byte-level agreement with the gold. Equivalence rules permit differences in blank lines, trailing whitespace, and formatting choices where the instruction is silent; non-equivalence rules penalize missing content, wrong identifiers, duplicated blocks, and structural errors.

Judge self-agreement is high: 98.97\% of judged documents receive unanimous votes across the three samples. This measures repeatability of the same model and rubric, not agreement with an independent human gold standard, so we do not use it as an accuracy estimate. Table~\ref{tab:reclamation} breaks down the reclaimed runs by category; 96.2\% are also verified by deterministic whitespace checks, limiting sole reliance on the judge to the remaining content differences.

\begin{table}[H]
\centering
\small
\setlength{\tabcolsep}{3pt}
\begin{tabular}{lcrp{2.2cm}}
\toprule
\textbf{Category} & \textbf{Count} & \textbf{\%} & \textbf{Verification} \\
\midrule
Blank-line diffs & 2,512 & 90.3\% & Programmatic \\
Whitespace diffs & 163 & 5.9\% & Programmatic \\
Content diffs & 107 & 3.8\% & LLM-judge \\
\bottomrule
\end{tabular}
\caption{Reclamation breakdown (2,782 total reclaimed runs). 96.2\% of reclaimed runs are deterministically verified; only 3.8\% rely on the LLM judge.}
\label{tab:reclamation}
\end{table}

\subsection{Reclamation Examples}

\textbf{Blank-line differences (90.3\%).} The \aat~delegation boundary introduces extra newlines when the inner agent concatenates tool outputs. The following diff from an L1 text-insertion task illustrates a typical case:

\begin{scriptsize}
\begin{verbatim}
--- gold
+++ final
@@ -5,3 +5,4 @@
 Tina discussed orchestration during the code audit.
 Henry discussed telemetry during the code audit.
+
 Henry discussed latency during the code audit.
\end{verbatim}
\end{scriptsize}

\noindent The content is identical; only a blank line was inserted before the last sentence. Programmatic blank-line stripping confirms exact match. This pattern accounts for 2,512 of 2,782 reclamations.

\textbf{Equation/mermaid inline-placement ambiguity (22 of 107 judge cases).} Instructions such as ``add the formula: \verb|$$...$$|'' do not specify whether the delimiter should start on a new line or continue inline after the preceding sentence (e.g., \texttt{`Quinn presented the key formula:\textbackslash n\$\$'} vs.\ \texttt{`Quinn presented the key formula:\$\$'}). The judge treats both as equivalent since the instruction is silent on line-break placement.

\textbf{Append-placement ambiguity (24 of 107 judge cases).} Instructions to append or insert text do not specify whether the new content starts on its own line or continues the previous line; the judge accepts either interpretation as long as the two are separated by whitespace. Content fused onto the previous line with no whitespace at all is rejected (Appendix~\ref{app:sonnet_gap}). The remaining 61 judge cases are a mix of exact-content matches differing only by a trailing newline (25) and other minor, instruction-silent formatting divergences (36).

\subsection{Calibration Asymmetry}

Calibration disproportionately affects \aat~configurations because delegation systematically introduces formatting divergence (extra blank lines at concatenation points). Restricting to the primary 15-configuration analysis (5 \dte~baselines vs.\ 10 \aat~configs with Opus/Sonnet inner) on L4--L5, \aat~reclaims 15.6\% of all runs via calibration versus 12.1\% for \dte---an observed but modest asymmetry. Without calibration, \aat's success rates would be somewhat more underestimated relative to \dte, mildly biasing against the capability-transfer estimates; the following subsection examines which conclusions are and are not sensitive to this metric choice.

\subsection{Sensitivity of Findings to the Calibration Metric}
\label{app:calibration_sensitivity}

We compare all four success signals: raw whitespace-normalized hash, blank-line-tolerant, whitespace-semantic, and calibrated. Across these signals, the seven primary stronger-inner contrasts retain positive point estimates and the substantive pattern of large gains for weak clients. Metric choice does affect magnitudes, the compression of clients under a fixed inner model, and claims about same-model practical equivalence; we therefore base the formal tests in the paper on the designated primary calibrated metric and treat the alternatives as sensitivity analyses rather than asserting identical hypothesis verdicts. Table~\ref{tab:raw_vs_calibrated} reports the raw and calibrated endpoints side by side on L4--L5.

\begin{table}[t]
\centering
\small
\setlength{\tabcolsep}{4pt}
\begin{tabular*}{\columnwidth}{@{\extracolsep{\fill}}l cc cc cc@{}}
\toprule
& \multicolumn{2}{c}{\dte} & \multicolumn{4}{c}{\aat} \\
\cmidrule(lr){2-3} \cmidrule(lr){4-7}
& & & \multicolumn{2}{c}{$\to$Opus} & \multicolumn{2}{c}{$\to$Sonnet} \\
\cmidrule(lr){4-5} \cmidrule(lr){6-7}
\textbf{Client} & Raw & Cal. & Raw & Cal. & Raw & Cal. \\
\midrule
Qwen3 32B     & 6.3  & 11.0 & 69.0 & 94.7 & 59.7 & 70.0 \\
DeepSeek-V3.2 & 33.3 & 33.3 & 72.3 & 95.0 & 69.0 & 81.7 \\
Haiku         & 27.7 & 47.7 & 75.7 & 93.7 & 69.0 & 77.0 \\
Sonnet        & 68.7 & 83.7 & 77.7 & 93.3 & 68.7 & 77.7 \\
Opus          & 75.7 & 96.3 & 74.3 & 95.3 & 65.7 & 78.7 \\
\bottomrule
\end{tabular*}
\caption{Raw (whitespace-normalized hash) vs.\ calibrated success rates (\%) on L4--L5 for the 15 primary configurations. No hypothesis verdict changes between the two metrics; the same-model comparisons (Sonnet row under \aat{$\to$}Sonnet, Opus row under \aat{$\to$}Opus) are the one place calibration favors \dte.}
\label{tab:raw_vs_calibrated}
\end{table}

Two aspects of the raw--calibrated relationship deserve note. First, calibration is not uniformly favorable to \aat: in the same-model comparisons it works \emph{against} it. Under the raw metric, Sonnet's same-model gap is 0.0pp (68.7\% vs.\ 68.7\%) and Opus's is 1.3pp; under calibration, the corresponding gaps are 6.0pp and 1.0pp. Second, the tight 2.0pp client spread under \aat{$\to$}Opus (\S\ref{sec:results:success}) is partly a product of calibration: the raw spread is 8.7pp (69.0--77.7\%), because formatting divergence varies with how each client phrases its delegated request. The capability-transfer pattern remains visible---raw uplifts are +9.0 to +62.7pp for the four weaker clients (Opus: $-1.4$pp)---but the degree of client compression is metric-dependent and is not itself an equivalence result.

\begin{figure*}[t]
\centering
\resizebox{0.6\textwidth}{!}{%
\begin{tikzpicture}[
    cell/.style={minimum width=1.15cm, minimum height=0.62cm, font=\scriptsize, anchor=center},
    header/.style={minimum width=1.15cm, minimum height=0.62cm, font=\scriptsize\bfseries, anchor=center},
    rowlbl/.style={minimum width=1.35cm, minimum height=0.62cm, font=\scriptsize, anchor=east},
]
\begin{scope}[xshift=9.0cm]
\node[font=\small] at (2.875, 0.7) {\textit{\scriptsize \aat~inner model}};
\draw[gray!60] (0.575, 0.42) -- (0.575, 0.37) -- (6.325, 0.37) -- (6.325, 0.42);
\node[header] at (0.0, 0) {DTE};
\node[header] at (1.15, 0) {Qwen};
\node[header] at (2.30, 0) {DS};
\node[header] at (3.45, 0) {Haiku};
\node[header] at (4.60, 0) {Opus};
\node[header] at (5.75, 0) {Sonnet};
% Row: Qwen
\node[rowlbl] at (-0.625, -0.62) {Qwen 3};
\node[cell, fill=red!20] at (0.0, -0.62) {.110};
\node[cell, fill=red!18] at (1.15, -0.62) {.130};
\node[cell, fill=orange!12] at (2.30, -0.62) {.307};
\node[cell, fill=orange!15] at (3.45, -0.62) {.380};
\node[cell, fill=green!25] at (4.60, -0.62) {.947};
\node[cell, fill=green!15] at (5.75, -0.62) {.700};
% Row: DeepSeek
\node[rowlbl] at (-0.625, -1.24) {DeepSeek};
\node[cell, fill=orange!12] at (0.0, -1.24) {.333};
\node[cell, fill=red!18] at (1.15, -1.24) {.157};
\node[cell, fill=orange!12] at (2.30, -1.24) {.353};
\node[cell, fill=orange!15] at (3.45, -1.24) {.473};
\node[cell, fill=green!25] at (4.60, -1.24) {.950};
\node[cell, fill=green!20] at (5.75, -1.24) {.817};
% Row: Haiku
\node[rowlbl] at (-0.625, -1.86) {Haiku};
\node[cell, fill=orange!15] at (0.0, -1.86) {.477};
\node[cell, fill=red!18] at (1.15, -1.86) {.150};
\node[cell, fill=orange!12] at (2.30, -1.86) {.323};
\node[cell, fill=orange!15] at (3.45, -1.86) {.500};
\node[cell, fill=green!25] at (4.60, -1.86) {.937};
\node[cell, fill=green!20] at (5.75, -1.86) {.770};
% Row: Sonnet
\node[rowlbl] at (-0.625, -2.48) {Sonnet};
\node[cell, fill=green!15] at (0.0, -2.48) {.837};
\node[cell, fill=red!18] at (1.15, -2.48) {.137};
\node[cell, fill=orange!12] at (2.30, -2.48) {.313};
\node[cell, fill=orange!15] at (3.45, -2.48) {.440};
\node[cell, fill=green!25] at (4.60, -2.48) {.933};
\node[cell, fill=green!20] at (5.75, -2.48) {.777};
% Row: Opus
\node[rowlbl] at (-0.625, -3.10) {Opus};
\node[cell, fill=green!25] at (0.0, -3.10) {.963};
\node[cell, fill=red!18] at (1.15, -3.10) {.133};
\node[cell, fill=orange!12] at (2.30, -3.10) {.327};
\node[cell, fill=orange!15] at (3.45, -3.10) {.443};
\node[cell, fill=green!25] at (4.60, -3.10) {.953};
\node[cell, fill=green!20] at (5.75, -3.10) {.787};
\draw[thick, decorate, decoration={brace, amplitude=4pt, mirror}]
    (4.025, -3.5) -- (6.325, -3.5) node[midway, below=5pt, font=\scriptsize\itshape] {Strong inner};
\end{scope}
\end{tikzpicture}
}
\caption{\textbf{Calibrated success on L4--L5} across the full $5 \times 6$ configuration space (5 clients $\times$ \{\dte{} + 5 inner models\}). Success varies more across inner-model columns than across client rows. The Opus-inner column has a descriptively higher and tighter range (.933--.953, 2.0pp); these ranges are not simultaneous equivalence tests across clients.}
\label{fig:heatmap}
\end{figure*}

\section{Error Recovery Details}
\label{app:errors}

Table~\ref{tab:error_recovery_detail} presents error recovery statistics on L3/L5 tasks (those with error triggers). The dominant error types are \texttt{protected\_region\_violation} (text tools applied to media blocks) and \texttt{invalid\_path} (references to nonexistent documents). Recovery behavior differs sharply by error type: most configurations recover from \texttt{invalid\_path} at near-100\% rate, as the error message provides sufficient information for any model to retry with the correct path---the one exception is DTE(DeepSeek-V3.2), which recovers only 11.1\% of the time (2/18), despite the same informative error message. Protected-region violations are harder: DTE(Qwen3 32B) recovers from only a small fraction, while \aat~with strong inner models achieves substantially higher rates.

\begin{table}[t]
\centering
\small
\setlength{\tabcolsep}{4pt}
\begin{tabular*}{\columnwidth}{@{\extracolsep{\fill}}lrccc@{}}
\toprule
\textbf{Config} & \textbf{Err.} & \textbf{Recov.} & \textbf{Avoid.} & \textbf{Succ.} \\
\midrule
\dte(Opus) & 18 & 100.0\% & 74.3\% & 99.7\% \\
\dte(Sonnet) & 20 & 95.0\% & 74.3\% & 91.7\% \\
\dte(Haiku) & 49 & 67.3\% & 49.7\% & 67.7\% \\
\dte(DeepSeek-V3.2) & 31 & 12.9\% & 50.3\% & 51.7\% \\
\dte(Qwen3 32B) & 136 & 13.2\% & 18.3\% & 25.3\% \\
\midrule
\aat($\cdot${$\to$}Opus) & 20.6 & 88.3\% & 71.5\% & 96.9\% \\
\aat($\cdot${$\to$}Sonnet) & 23.2 & 76.7\% & 74.7\% & 88.7\% \\
\bottomrule
\end{tabular*}
\caption{Error recovery on L3/L5 tiers (calibrated success). ``Err.'': total tool-execution failures across 300 runs (DTE) or mean per client (\aat). ``Recov.'': pooled fraction of error-encountering runs that succeeded. ``Avoid.'': mean fraction of runs avoiding errors entirely. ``Succ.'': mean overall calibrated success rate. \aat~rows average over the 5 clients paired with that inner model.}
\label{tab:error_recovery_detail}
\end{table}

\section{Token Cost Details}
\label{app:tokens}

\begin{figure}[t]
\centering
\includegraphics[width=0.8\columnwidth]{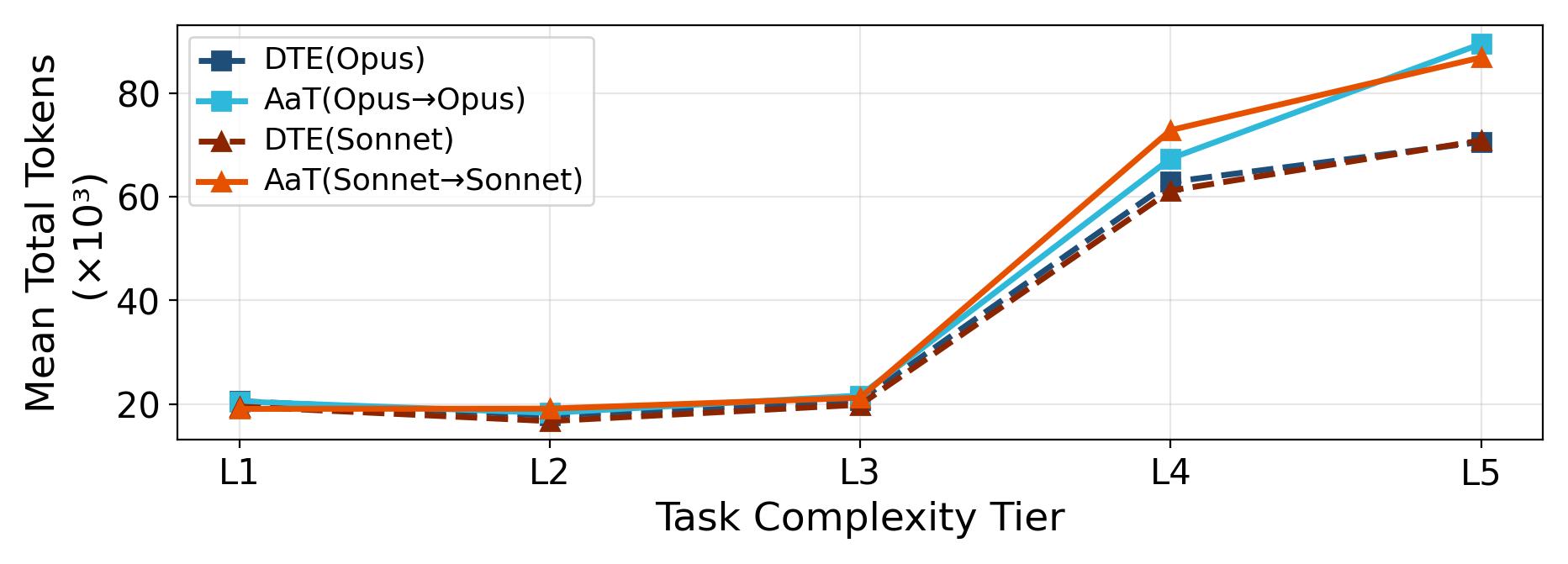}
\caption{\textbf{Token consumption} (same-model Opus and Sonnet matchups): curves overlap on L1--L3 and separate on L4--L5, where \aat~adds $\sim$7--27\% over \dte.}
\label{fig:tokens}
\end{figure}

\subsection{Empirical Check of Cost Drivers}
The analytical accounting model (Eqs.~\ref{eq:dte_cost}--\ref{eq:aat_cost} in \S\ref{sec:formulation}) identifies tool-schema transmission, conversation-history accumulation, and trajectory length as cost drivers. As a coarse empirical diagnostic, for each architecture we predict run $i$ as its realized LLM-call count multiplied by the leave-one-run-out median tokens per call, $\widehat C_i=k'_i\,\mathrm{median}_{j\neq i}(C_j/k'_j)$. Because this heuristic uses realized call count and an empirical architecture-level token rate, it is not an independent validation of the equations; the following correlations and errors describe how much run-level variation this summary captures:
\begin{itemize}
    \item Overall Pearson correlation: $r = 0.951$.
    \item \dte~sub-model: $r = 0.980$, mean absolute percentage error (MAPE) = 15.2\%.
    \item \aat~sub-model: $r = 0.931$, MAPE = 24.1\%.
\end{itemize}
The heuristic captures direction and broad magnitude but systematically underpredicts \aat~costs. The residual is consistent with inner-agent retry and history growth not represented by a constant tokens-per-call rate: failed tool calls generate additional conversational context, and the inner agent's larger token overhead on L4--L5 (\S\ref{sec:results:costs}) compounds this effect.

\subsection{Effect of Prompt Caching}
\label{app:caching}

The token counts in \S\ref{sec:results:scaling} and Table~\ref{tab:scaling_tokens} are uncached. Because the tool schema is static and retransmitted every turn, it is the most cacheable object in the request, and one might ask whether prompt caching erases \dte's cost disadvantage. It does not; it compresses the gap while leaving its structure intact.

We apply an idealized caching model using Anthropic's published multipliers (a cache \emph{write} costs $1.25\times$ the base input rate, a \emph{read} $0.10\times$) under the most \dte-favorable assumptions: a persistent within-run cache with a 100\% hit rate on every call after the first. For each model we fit the mean per-run input as $A + B\!\cdot\!N$ over the four scale points ($N$ = tool count); the slope $B$ (${\sim}550$--$620$ tokens per tool, retransmitted every call) is the schema-growth term, which caching bills once as a write and on the remaining $k'_c{-}1$ calls as reads. At the observed mean call count $k'_c \approx 6.4$ for \dte, the schema term is deflated by a factor $f = (1.25 + 0.10(k'_c{-}1))/k'_c \approx 0.28$---a $3.6\times$ discount on the schema portion, not the $10\times$ headline read discount, because the write and the small call count dominate the average. The scale-independent remainder $A$ and all output tokens are held at their measured values.

Under this model, \dte's 21$\to$200 growth compresses from $+270$--$307\%$ to $+102$--$121\%$ (still $\sim\!2\times$), and the \dte-over-\aat~cost premium at 200 tools compresses from ${\sim}3\times$ to ${\sim}1.2$--$1.3\times$. Three properties survive caching. First, \dte~cost remains \emph{linear in $N$}, only with a shallower slope, so caching pushes the crossover point outward rather than removing it. Second, this is an idealized upper bound on caching's benefit: real cache TTLs, low-QPS traffic, and any edit to a single tool's schema (which invalidates the shared prefix) all reduce the hit rate and restore cost toward the uncached line. Third, and independent of price entirely, a large flat tool schema permanently occupies context window on every turn---tens of thousands of tokens at 200 tools---crowding out conversation history and task content; this occupancy is unaffected by any billing discount and becomes the binding constraint well before the 500+ tool regime.

\section{Same-Model Gaps: Case Studies}
\label{app:delegation_loss}

This appendix traces the two same-model gaps reported in \S\ref{sec:results:success}: the Opus gap on L4 and the Sonnet gap on L4--L5.

\subsection{Opus: Concentration of the L4 Gap}

To characterize the same-model gap, we examine Opus \dte~(93.3\%) vs.\ \aat(Opus$\to$Opus) (90.7\%) on L4---a 2.6pp observed gap. Tracing every run where the two architectures' outcomes differ (12 of 150 L4 runs) shows that the observed gap is concentrated in one ambiguous instruction pattern rather than spread across multiple failure modes.

\textbf{A single ambiguous separator accounts for the entire gap.} All 12 differing runs belong to the same ``consolidation'' template (8 of 50 L4 tasks), which asks the agent to insert the literal separator \verb|'\n---\n\n'|. The gold state always preserves the leading blank line before \verb|---|; the only observed disagreement across both architectures is whether the agent emits one or two newlines before it:

\begin{scriptsize}
\begin{verbatim}
Gold:    '...\n\n---\n\n' (blank line BEFORE ---)
Failure: '...\n---\n\n'   (no blank line before ---)
\end{verbatim}
\end{scriptsize}

\noindent Across the 24 runs on these 8 tasks (3 repetitions each), \dte~fails 10 (41.7\%) and \aat~(Opus{$\to$}Opus) fails 14 (58.3\%)---a net of 4 extra failures out of 150 L4 runs, i.e.\ 2.7pp, which alone accounts for essentially the entire observed gap. The remaining 42 L4 task types (126 runs) score 100\%/100\% under both architectures and contribute nothing to the gap.

\textbf{The template is stochastic; the architecture difference remains uncertain.} Both \dte~and \aat~(Opus{$\to$}Opus) flip outcomes across repetitions of the \emph{same} task (e.g., one task alternates true/false/true across its 3 reps under \dte), showing substantial per-call sampling variance in how Opus interprets the separator string. We also verified that the \aat~client passes the literal instruction---including the exact \verb|'\n---\n\n'| string---through to the inner agent unabridged, ruling out omission of that string as the failure mechanism. However, with only 24 runs from eight instances of this template, the four-failure difference cannot distinguish a systematic architecture effect from sampling variation. This case study therefore localizes the observed L4 gap but does not explain it causally or negate the aggregate same-model uncertainty reported in \S\ref{sec:results:success}.

\subsection{Sonnet: A Separator-Omission Failure Mode}
\label{app:sonnet_gap}

On L4--L5, \aat(Sonnet{$\to$}Sonnet) reaches 77.7\% versus 83.7\% for \dte(Sonnet), a $-6.0$pp estimate (\S\ref{sec:results:success}). We trace every failing run in both configurations (300 runs each) and in the four other client{$\to$}Sonnet configurations.

\textbf{The gap does not follow the client's request.} If the deficit arose from information lost in delegation, failed runs should carry less faithful requests than successful ones, and clients that forward the task verbatim should avoid it. However, neither of these holds. In \aat(Sonnet{$\to$}Sonnet), the similarity between the client's request and the original instruction (as in Table~\ref{tab:fidelity}, here restricted to L4--L5) is the same in failed and successful runs (0.68 vs.\ 0.68). Every client{$\to$}Sonnet configuration falls below \dte(Sonnet), and the lowest is \aat(Qwen3 32B{$\to$}Sonnet) at 70.0\%, whose client forwards the instruction almost verbatim (mean similarity 0.99 over the 290 runs in which it delegated). The deficit therefore follows the inner Sonnet agent rather than the client's paraphrase.

\textbf{The gap concentrates in one execution failure mode.} Many failing runs append content without any separator, fusing it onto the preceding line:

\begin{scriptsize}
\begin{verbatim}
Gold:    '...Sam will draft the summary.\nIncludes action from plan...'
Failure: '...Sam will draft the summary.Includes action from plan...'
Gold:    '...Ivy authored this on API redesign.\n```mermaid'
Failure: '...Ivy authored this on API redesign.```mermaid'
\end{verbatim}
\end{scriptsize}

\noindent The second case is a structural error: a mermaid fence that does not start a line no longer renders. Such fusions contain no whitespace at all. Apart from equations placed directly after an introducing colon, which calibration treats as an instruction-silent placement choice (Appendix~\ref{app:calibration}), the LLM judge rejects them. We call a failing run \emph{glued-only} if inserting a line break at every fusion point makes all of its documents match the gold state under blank-line-tolerant normalization. Table~\ref{tab:sonnet_glue} counts these runs.

\begin{table}[h]
\centering
\small
\setlength{\tabcolsep}{4pt}
\begin{tabular}{lcc}
\toprule
\textbf{Config (L4--L5)} & \textbf{Failures} & \textbf{Glued-only} \\
\midrule
\dte(Sonnet)                       & 49 & 25 \\
\aat(Sonnet{$\to$}Sonnet)          & 67 & 39 \\
\aat(Qwen3 32B{$\to$}Sonnet)       & 90 & 44 \\
\aat(DeepSeek-V3.2{$\to$}Sonnet)   & 55 & 25 \\
\aat(Haiku{$\to$}Sonnet)           & 69 & 34 \\
\aat(Opus{$\to$}Sonnet)            & 64 & 31 \\
\midrule
\dte(Opus)                         & 11 & 0 \\
\aat(Opus{$\to$}Opus)              & 14 & 0 \\
\bottomrule
\end{tabular}
\caption{Failing runs and glued-only failures on L4--L5 (300 runs per configuration, calibrated success). A glued-only run would match the gold state if a line break were inserted at each point where appended content is fused onto the preceding line.}
\label{tab:sonnet_glue}
\end{table}

Sonnet produces this failure under \dte~as well, but more often as an inner agent (39 vs.\ 25 glued-only runs), whereas Opus never produces it under either architecture. The remaining failures are similar in number (28 vs.\ 24). If glued-only runs were scored as successes, \dte(Sonnet) would reach 92.0\% and \aat(Sonnet{$\to$}Sonnet) 90.7\%, a $-1.3$pp gap. As with the Opus case study, this analysis localizes the gap; it does not explain why inner Sonnet omits separators more often.

\section{Statistical Details}
\label{app:stats}

\subsection{Unit of Analysis and Test Selection}

Each configuration contains three stochastic repetitions of the same tasks, and the same task set is evaluated across configurations. We therefore treat the \emph{task}, rather than the individual run, as the independent unit. For a pair of configurations, we average the binary calibrated-success outcomes over the three repetitions of each task and apply a paired $t$-test to the resulting task means ($100$ paired tasks for L4--L5 and $250$ when all tiers are pooled). The paired mean difference is directly interpretable as a percentage-point success-rate difference, and $d_z$ standardizes it by the sample standard deviation of the paired task differences. Confidence intervals jointly resample tasks, retaining all repetitions and both configurations within every sampled cluster (20{,}000 resamples). Token comparisons use the same task-paired construction. Error-recovery summaries remain descriptive because conditioning on encountering an error selects different subsets of runs under different architectures.

The seven stronger-inner comparisons use a one-sided alternative, \aat$>\dte$, matching the directional capability-transfer hypothesis fixed by the a-priori model ranking. Same-model architectural differences and exploratory scaling comparisons are two-sided. Inner-model ordering uses Spearman $\rho$ with exact permutation $p$-values for $n \leq 8$, where the usual asymptotic approximation is unreliable.

\paragraph{Post-hoc equivalence analysis.}
Failure to reject a difference is not evidence of equivalence. For the two claims that require practical parity---same-model Opus and the weakest-client-to-Opus substitution---we therefore use TOST on the paired task means. We define $\pm5$pp as an explicitly post-hoc service-level tolerance: it is small relative to the 9.7--83.7pp capability-transfer gains and to the gaps between adjacent \dte~models, while still representing a potentially meaningful production change. To expose dependence on that choice, we also report a stricter $\pm3$pp sensitivity analysis. Equivalence requires the 90\% interval to lie within the selected margin.

\subsection{Multiple Testing Correction}
We apply BH FDR correction separately to two declared families: the seven stronger-inner success tests and the nine exploratory same-model scaling comparisons (3 models $\times$ 3 scale points). The standalone interaction and exact rank-correlation tests address distinct hypotheses and are identified as such. Tables label adjusted values as $p_{\mathrm{BH}}$; unadjusted descriptive analyses are not called significant.

\subsection{Precision}
We do not report observed post-hoc power, which is largely a transformation of the attained $p$-value. Precision is instead conveyed by task-level confidence intervals and, where parity is substantively relevant, by equivalence tests against explicit margins. A full cell contains 250 distinct tasks with three repetitions each; an L4--L5 comparison contains 100 distinct tasks with three repetitions. Repetitions reduce Monte Carlo noise but do not increase the number of independent task units.

\begin{table}[H]
\centering
\small
\setlength{\tabcolsep}{3pt}
\begin{tabular}{llrrr}
\toprule
\textbf{Client} & \textbf{Inner} & $\boldsymbol{\Delta}$ \textbf{(pp)} & \textbf{95\% CI} & $\boldsymbol{d_z}$ \\
\midrule
Sonnet          & Opus   & $+9.7$  & $[2.7,17.0]$  & 0.31 \\
Haiku           & Opus   & $+46.0$ & $[37.7,54.3]$ & 1.17 \\
Haiku           & Sonnet & $+29.3$ & $[21.3,37.3]$ & 0.63 \\
DeepSeek-V3.2   & Opus   & $+61.7$ & $[53.3,70.0]$ & 1.68 \\
DeepSeek-V3.2   & Sonnet & $+48.3$ & $[40.3,56.3]$ & 1.12 \\
Qwen3 32B       & Opus   & $+83.7$ & $[77.3,89.3]$ & 3.07 \\
Qwen3 32B       & Sonnet & $+59.0$ & $[51.0,66.7]$ & 1.50 \\
\bottomrule
\end{tabular}
\caption{Primary stronger-inner contrasts on L4--L5. $\Delta$ is \aat~minus \dte; intervals jointly bootstrap the 100 paired tasks. All seven directional paired tests satisfy $p_{\mathrm{BH}}<0.01$ (smallest-margin comparison: Sonnet$\to$Opus, $p_{\mathrm{BH}}=0.004$).}
\label{tab:primary_contrasts}
\end{table}

\section{Full Results Tables}
\label{app:full_results}

Table~\ref{tab:full_results} presents calibrated success rates for all 15 system configurations (5 clients $\times$ \{\dte{} + 2 strong inner models\}) under \aat~architecture across all 5 tiers. This is the complete per-tier breakdown underlying Table~\ref{tab:main_results} in the main text.

\newcommand{\up}[1]{{\color{supported}\scriptsize{(+#1)}}}
\newcommand{\dn}[1]{{\color{notsupported}\scriptsize{(--#1)}}}
\newcommand{\zd}{{\color{black}\scriptsize{(+0)}}}

\begin{table*}[t]
\centering
\scriptsize
\setlength{\tabcolsep}{8pt}
\begin{tabular}{ll|ccccc}
\toprule
\textbf{Client} & \textbf{Config} & \textbf{L1} & \textbf{L2} & \textbf{L3} & \textbf{L4} & \textbf{L5} \\
\midrule
\multirow{3}{*}{Qwen3 32B}
& \cellcolor{lightgray}DTE & \cellcolor{lightgray}74.0 & \cellcolor{lightgray}62.7 & \cellcolor{lightgray}48.0 & \cellcolor{lightgray}19.3 & \cellcolor{lightgray}2.7 \\
& \aat{$\to$}Opus & 94.0 \up{20} & 92.0 \up{29} & 94.7 \up{47} & 96.0 \up{77} & 93.3 \up{91} \\
& \aat{$\to$}Sonnet & 94.7 \up{21} & 90.0 \up{27} & 96.7 \up{49} & 74.0 \up{55} & 66.0 \up{63} \\
\midrule
\multirow{3}{*}{DeepSeek-V3.2}
& \cellcolor{lightgray}DTE & \cellcolor{lightgray}78.7 & \cellcolor{lightgray}80.0 & \cellcolor{lightgray}77.3 & \cellcolor{lightgray}40.7 & \cellcolor{lightgray}26.0 \\
& \aat{$\to$}Opus & 93.3 \up{15} & 92.7 \up{13} & 100.0 \up{23} & 90.0 \up{49} & 100.0 \up{74} \\
& \aat{$\to$}Sonnet & 95.3 \up{17} & 92.7 \up{13} & 100.0 \up{23} & 77.3 \up{37} & 86.0 \up{60} \\
\midrule
\multirow{3}{*}{Haiku}
& \cellcolor{lightgray}DTE & \cellcolor{lightgray}94.0 & \cellcolor{lightgray}82.0 & \cellcolor{lightgray}97.3 & \cellcolor{lightgray}57.3 & \cellcolor{lightgray}38.0 \\
& \aat{$\to$}Opus & 92.7 \dn{1} & 96.0 \up{14} & 100.0 \up{3} & 96.7 \up{39} & 90.7 \up{53} \\
& \aat{$\to$}Sonnet & 96.0 \up{2} & 95.3 \up{13} & 100.0 \up{3} & 76.7 \up{19} & 77.3 \up{39} \\
\midrule
\multirow{3}{*}{Sonnet}
& \cellcolor{lightgray}DTE & \cellcolor{lightgray}98.7 & \cellcolor{lightgray}89.3 & \cellcolor{lightgray}100.0 & \cellcolor{lightgray}84.0 & \cellcolor{lightgray}83.3 \\
& \aat{$\to$}Opus & 94.0 \dn{5} & 96.0 \up{7} & 100.0 \zd & 96.7 \up{13} & 90.0 \up{7} \\
& \aat{$\to$}Sonnet & 94.7 \dn{4} & 96.0 \up{7} & 100.0 \zd & 75.3 \dn{9} & 80.0 \dn{3} \\
\midrule
\multirow{3}{*}{Opus}
& \cellcolor{lightgray}DTE & \cellcolor{lightgray}92.7 & \cellcolor{lightgray}97.3 & \cellcolor{lightgray}100.0 & \cellcolor{lightgray}93.3 & \cellcolor{lightgray}99.3 \\
& \aat{$\to$}Opus & 94.0 \up{1} & 96.0 \dn{1} & 100.0 \zd & 90.7 \dn{3} & 100.0 \up{1} \\
& \aat{$\to$}Sonnet & 94.0 \up{1} & 86.7 \dn{11} & 100.0 \zd & 76.0 \dn{17} & 81.3 \dn{18} \\
\bottomrule
\end{tabular}
\caption{Complete calibrated success rates (\%) for \aat~analysis (15 configurations $\times$ 5 tiers). Clients ordered by a-priori capability ranking (weak $\to$ strong). Deltas (pp) show \aat~improvement (\color{supported}{green}\color{black}) or degradation (\color{notsupported}{red}\color{black}) relative to the \dte~baseline for that client.}
\label{tab:full_results}
\end{table*}

\section{Tool-Count Scaling Experiment Details}
\label{app:scaling}

\subsection{Distractor Service Catalog}

We add distractor tools from 9 services spanning a semantic-proximity spectrum from document management: \emph{high confusion} (Knowledge Base, Content Management, Notes---share vocabulary like ``content'', ``insert'', ``search'', ``media''), \emph{medium confusion} (Project Management, Data Storage, Messaging---structural overlap with different domain nouns), and \emph{low confusion} (CI/CD, Monitoring, IAM---clearly different domains). Each service contributes $\sim$10 tools at the 50/100-tool scale points; at 200 tools, each active service is expanded to $\sim$20 tools via additional variant operations (e.g., \texttt{bulk\_create\_articles}, \texttt{archive\_article}). Table~\ref{tab:scaling_composition} lists the service composition at each scale point.

\begin{table}[t]
\centering
\small
\setlength{\tabcolsep}{4pt}
\begin{tabular}{@{}c p{\dimexpr\columnwidth-3.15cm\relax} c@{}}
\toprule
\textbf{Scale} & \textbf{Services active} & \textbf{Agent-tools} \\
 & & \textbf{(\aat)} \\
\midrule
21  & --- (baseline) & 1 \\
50  & KB, PM, Storage & 4 \\
100 & +CMS, Notes, Messaging, CI/CD & 8 \\
200 & +Monitoring, IAM (all expanded to $\sim$20 tools) & 10 \\
\bottomrule
\end{tabular}
\caption{Scale-point composition. KB = Knowledge Base, PM = Project Management, CMS = Content Management System. Under \dte, the client sees all active distractor tools in a flat list alongside the 21 real tools; under \aat, the client sees one agent-tool per active service.}
\label{tab:scaling_composition}
\end{table}

Distractor tool names omit service prefixes (e.g., \texttt{create\_article}, not \texttt{kb\_create\_article}) so that name collisions with real tools (e.g., \texttt{create\_article} vs.\ \texttt{create\_document}) must be resolved by the schema description, not by a free prefix heuristic. Distractor tools execute and return plausible, input-derived success responses (e.g., a generated article ID, echoed title, computed word count) and never return errors, so the agent cannot use failure signals to filter them out. Under \aat, all agent-tools (the one real \texttt{unidoc\_management\_agent} and $K{-}1$ mock service agents) share an identical single-parameter schema (\texttt{request}: string) with no structural signal distinguishing the real agent from mocks; mock agents return a plausible completion summary without invoking any real execution.

\subsection{The 21-Tool Anchor: A Prompt Confound and Its Correction}

The main experiment's \dte~client prompt (\texttt{DTE\_CLIENT\_SYSTEM\_PROMPT}) explicitly enumerates the 5 tool categories and 5 execution rules; the scaling experiment's \dte~prompt (\texttt{SCALING\_DTE\_SYSTEM\_PROMPT}) is a shorter, more generic prompt needed to remain valid as new distractor services are added. Splicing the main experiment's 21-tool \dte~baseline directly onto the scaling experiment's 50/100/200-tool points confounds tool count with prompt wording: in an early check, Haiku's L4 success rate appeared to jump from 26.7\% (21 tools, main-experiment prompt) to 56.0\% (50 tools, scaling-experiment prompt)---an artifact of prompt wording, not a tool-count effect (confirmed by comparable tool-call and budget-exhaustion counts across the two configurations). We therefore reran the 21-tool \dte~condition (900 runs: 3 models $\times$ 2 tiers $\times$ 50 tasks $\times$ 3 reps) through the scaling experiment's own architecture and prompt, at scale\_point=21 with zero distractor services, giving a same-prompt anchor directly comparable to the 50/100/200 points. All \dte~numbers reported in \S\ref{sec:results:scaling} and this appendix use this corrected anchor.

The \aat 21-tool point is reused from the main experiment without a rerun, and therefore differs from the 50/100/200 conditions in both client prompt and tool count. The small observed change from 21 to 50 tools (Opus: 93.3\% vs.\ 93.7\%; Sonnet: 85.7\% vs.\ 84.3\%; Haiku: 72.7\% vs.\ 72.7\%) cannot isolate prompt insensitivity because both factors change simultaneously. We retain the 21-tool value as a visibly identified cross-experiment reference, but exclude it from \aat~trend and growth inference. The fully comparable \aat~window is therefore 50--200 tools; a same-prompt 21-tool rerun is required to extend that inference to 21 tools.

\subsection{Full Success-Rate Table}

Table~\ref{tab:scaling_success} reports calibrated success rate by model, architecture, tier, and scale point. A linear trend test (success rate vs.\ tool count, pooling all reps at each scale point) finds no significant slope for any model in either tier (all $p > 0.13$). Opus L4 shows the largest numerical drop across the four scale points ($-2.0$pp from 21 to 200 tools), but this does not reach significance ($p=0.43$); every other model-tier combination is flatter still.

\begin{table}[H]
\centering
\small
\setlength{\tabcolsep}{1.5pt}
\begin{tabular}{@{}ll@{\hspace{6pt}}cccc@{\hspace{6pt}}cccc@{}}
\toprule
& & \multicolumn{4}{c}{\textbf{L2}} & \multicolumn{4}{c}{\textbf{L4}} \\
\cmidrule(lr){3-6}\cmidrule(l){7-10}
\textbf{Model} & \textbf{Arch} & 21 & 50 & 100 & 200 & 21 & 50 & 100 & 200 \\
\midrule
\multirow{2}{*}{Opus}   & \dte     & 94.7 & 100.0 & 98.7 & 98.7 & 85.3 & 87.3 & 83.3 & 83.3 \\
                        & \aat & 96.0 & 98.0  & 98.0 & 98.0 & 90.7 & 89.3 & 88.0 & 88.0 \\
\multirow{2}{*}{Sonnet} & \dte     & 83.3 & 84.7  & 85.3 & 86.0 & 70.0 & 73.3 & 76.7 & 74.7 \\
                        & \aat & 96.0 & 93.3  & 93.3 & 94.0 & 75.3 & 75.3 & 77.3 & 78.7 \\
\multirow{2}{*}{Haiku}  & \dte     & 80.7 & 80.0  & 80.0 & 79.3 & 55.3 & 56.0 & 54.7 & 54.7 \\
                        & \aat & 80.7 & 84.0  & 84.0 & 84.0 & 64.7 & 61.3 & 62.7 & 57.3 \\
\bottomrule
\end{tabular}
\caption{Calibrated success rate (\%) by model, architecture, tier, and tool-count scale point. The \aat~21-tool column is a cross-experiment reference with a different client prompt; \aat~trend inference uses 50--200 tools, whereas the same-prompt \dte~series uses 21--200.}
\label{tab:scaling_success}
\end{table}

\begin{table}[H]
\centering
\small
\setlength{\tabcolsep}{2.5pt}
\begin{tabular}{llcc}
\toprule
\textbf{Model} & \textbf{Tier} & \textbf{\dte: 21--200} & \textbf{\aat: 50--200} \\
\midrule
Opus   & L2 & $+2.2\;[-2.9,7.3]$  & $\phantom{+}0.0\;[0.0,0.0]$ \\
Opus   & L4 & $-3.0\;[-9.1,3.6]$  & $-1.1\;[-4.1,1.4]$ \\
Sonnet & L2 & $+2.4\;[-2.6,6.9]$  & $+0.7\;[-1.7,3.1]$ \\
Sonnet & L4 & $+3.9\;[-0.5,9.1]$  & $+3.1\;[-3.4,9.7]$ \\
Haiku  & L2 & $-1.2\;[-5.3,2.3]$  & $\phantom{+}0.0\;[-5.1,4.7]$ \\
Haiku  & L4 & $-1.0\;[-9.0,6.8]$  & $-4.6\;[-12.6,3.4]$ \\
\bottomrule
\end{tabular}
\caption{Fitted success-rate change in percentage points over each architecture's comparable window, with 95\% task-bootstrap intervals. All intervals include zero, but the lower bounds permit declines as large as 9.1pp for \dte~(Opus) L4 and 12.6pp for \aat~(Haiku) L4; the intervals therefore do not establish equivalence or non-degradation.}
\label{tab:scaling_trends}
\end{table}

\subsection{Full Token-Cost Table}

Table~\ref{tab:scaling_tokens} reports mean total tokens per run (L2+L4 combined). Over the fully comparable 50--200 window, \dte's cost grows by $+170\%$ (Opus), $+152\%$ (Sonnet), and $+153\%$ (Haiku), or $2.5$--$2.7\times$, because the full tool schema is retransmitted every turn. \aat~changes by only $+11\%$ (Opus), $+5\%$ (Sonnet), and $-1\%$ (Haiku). This stability is driven by two compounding effects: the inner agent's 21-tool schema never changes regardless of scale (the dominant effect, since inner-agent tokens $\sim$40--45K dwarf client tokens at every scale point), and the client's own tool surface grows sub-linearly in total tool count $N$---each agent-tool wraps an entire service, so the client sees only $K \in \{4,8,10\}$ agent-tools as $N$ grows $\{50,100,200\}$. Client-side tokens grow $+47$--$51\%$ over that window, versus \dte's $+150$--$170\%$. At 200 tools, \dte~costs 135--147K tokens per run versus \aat's 47--51K, a roughly $3\times$ premium; the corresponding success-rate differences are estimated with uncertainty in Table~\ref{tab:scaling_h2h}.

\begin{table}[H]
\centering
\small
\setlength{\tabcolsep}{3pt}
\begin{tabular}{@{}ll@{\hspace{6pt}}cccc@{\hspace{6pt}}c@{}}
\toprule
\textbf{Model} & \textbf{Arch} & 21 & 50 & 100 & 200 & \textbf{50$\to$200} \\
\midrule
\multirow{2}{*}{Opus}   & \dte      & 36.1K & 54.4K & 79.5K & 147.1K & $+170\%$ \\
                        & \aat & 42.8K & 43.0K & 45.4K & 47.9K  & $+11\%$ \\
\multirow{2}{*}{Sonnet} & \dte      & 36.6K & 53.8K & 75.1K & 135.6K & $+152\%$ \\
                        & \aat & 46.0K & 48.8K & 49.1K & 51.0K  & $+5\%$ \\
\multirow{2}{*}{Haiku}  & \dte      & 36.3K & 57.5K & 82.0K & 145.6K & $+153\%$ \\
                        & \aat & 45.8K & 47.1K & 48.1K & 46.7K  & $-1\%$ \\
\bottomrule
\end{tabular}
\caption{Mean total tokens per run (thousands), L2+L4 combined. The growth column uses the fully comparable 50--200 window; the \aat~21-tool value is retained only as a cross-experiment reference.}
\label{tab:scaling_tokens}
\end{table}

\subsection{Tool Selection, Routing, and Error Rates}

Table~\ref{tab:scaling_selection} reports \dte~tool-selection accuracy (fraction of tool calls targeting a real document tool, not a distractor) and \aat~routing accuracy (fraction of client calls correctly routed to \texttt{unidoc\_management\_agent}), alongside tool-execution error rates for both architectures. \dte's tool-selection accuracy remains $>$99.6\% even at 200 tools for all three models (0 distractor invocations out of 300 runs for Opus, 3/300 for Sonnet, 9/300 for Haiku), and \aat's routing accuracy is 100\% at every scale point (0 misrouted calls out of 300 runs per condition). Thus neither architecture exhibits increasing distractor selection in this benchmark. The observed same-model \aat-minus-\dte~success differences range from 0.0 to $+6.0$pp, but none of the nine task-paired comparisons is significant after BH correction (Table~\ref{tab:scaling_h2h}); we treat them as descriptive rather than as evidence of an architectural accuracy advantage.

\begin{table}[t]
\centering
\small
\setlength{\tabcolsep}{1.5pt}
\begin{tabular}{@{}l@{\hspace{5pt}}ccc@{\hspace{5pt}}ccc@{\hspace{5pt}}ccc@{}}
\toprule
& \multicolumn{3}{c}{\textbf{\dte}} & \multicolumn{3}{c}{\textbf{\dte}} & \multicolumn{3}{c}{\textbf{\aat}} \\
& \multicolumn{3}{c}{\textbf{ToolSelAcc}} & \multicolumn{3}{c}{\textbf{Err.\ (\%)}} & \multicolumn{3}{c}{\textbf{Err.\ (\%)}} \\
\cmidrule(lr){2-4}\cmidrule(lr){5-7}\cmidrule(l){8-10}
\textbf{Model} & 50 & 100 & 200 & 50 & 100 & 200 & 50 & 100 & 200 \\
\midrule
Opus   & 1.000 & 1.000 & 1.000 & 1.0 & 1.0 & 1.7 & 1.3 & 1.0 & 2.0 \\
Sonnet & 1.000 & 1.000 & 0.999 & 4.7 & 6.0 & 6.0 & 1.7 & 1.3 & 1.0 \\
Haiku  & 1.000 & 1.000 & 0.996 & 15.0 & 13.7 & 11.0 & 13.3 & 12.3 & 13.0 \\
\bottomrule
\end{tabular}
\caption{\dte~tool-selection accuracy and error rates (\% of runs with $\geq$1 tool-execution error), by model and scale. \aat~routing accuracy is 100\% for all three models at every scale point (0 misrouted calls out of 300 runs each) and is omitted from the table. At 200 tools, distractor tools are invoked in 0/300 runs for Opus, 3/300 for Sonnet, and 9/300 for Haiku.}
\label{tab:scaling_selection}
\end{table}

\dte's planning-accuracy decomposition (tool-selection accuracy, parameter accuracy, sequence-alignment score; \S\ref{sec:evaluation}) shows only small descriptive changes across scale points for all three models---e.g., Opus's tool-selection accuracy is 0.590, 0.595, and 0.581 at 50, 100, and 200 tools, respectively, with similarly small observed changes in parameter accuracy and sequence alignment. We did not specify separate trend tests for these supplementary metrics, so they provide descriptive context rather than confirmatory evidence of invariance. Their values are lower than the raw tool-selection accuracy in Table~\ref{tab:scaling_selection} because they additionally penalize ordering and parameter mismatches against the gold sequence, not just real-vs-distractor discrimination.

\subsection{DTE vs.\ AaT Head-to-Head Estimates}

Table~\ref{tab:scaling_h2h} reports two-sided task-paired comparisons at the three fully common scale points. Each estimate averages repetitions within the 100 L2/L4 tasks, bootstraps those paired tasks for its confidence interval, and applies BH correction across all nine model--scale comparisons.

\begin{table}[H]
\centering
\scriptsize
\setlength{\tabcolsep}{4pt}
\begin{tabular}{l c cc cc}
\toprule
\textbf{Model} & \textbf{Scale} & \textbf{\dte} & \textbf{\aat} & $\boldsymbol{\Delta}$ \textbf{[95\% CI]} & $\boldsymbol{p_{\mathrm{BH}}}$ \\
\midrule
\multirow{3}{*}{Opus}   & 50  & 93.7\% & 93.7\% & $\phantom{+}0.0\;[-3.3,3.3]$  & 1.000 \\
                        & 100 & 91.0\% & 93.0\% & $+2.0\;[-0.7,5.3]$  & 0.204 \\
                        & 200 & 91.0\% & 93.0\% & $+2.0\;[-0.7,5.3]$  & 0.204 \\
\multirow{3}{*}{Sonnet} & 50  & 79.0\% & 84.3\% & $+5.3\;[-1.0,11.7]$ & 0.204 \\
                        & 100 & 81.0\% & 85.3\% & $+4.3\;[-1.3,10.0]$ & 0.204 \\
                        & 200 & 80.3\% & 86.3\% & $+6.0\;[-1.0,13.0]$ & 0.204 \\
\multirow{3}{*}{Haiku}  & 50  & 68.0\% & 72.7\% & $+4.7\;[0.0,9.7]$   & 0.204 \\
                        & 100 & 67.3\% & 73.3\% & $+6.0\;[1.0,11.3]$  & 0.204 \\
                        & 200 & 67.0\% & 70.7\% & $+3.7\;[-1.0,8.7]$  & 0.204 \\
\bottomrule
\end{tabular}
\caption{L2+L4 combined calibrated success rate, \dte~vs.\ same-model \aat. $\Delta$ is \aat~minus \dte~in percentage points; intervals jointly bootstrap the 100 paired tasks. Two-sided paired-test $p$-values are BH-adjusted across all nine comparisons. None is significant at 0.05, and non-significance is not interpreted as equivalence.}
\label{tab:scaling_h2h}
\end{table}

\subsection{Sonnet Single-Call Violations}

Under \aat, the client system prompt requests a single delegation call per task (\S\ref{sec:scaling_setup}). Sonnet calls the agent wrapper more than once in 22.3\%, 12.3\%, and 18.7\% of runs at 50, 100, and 200 tools respectively; Opus and Haiku never do so (0/300 at every scale). All Sonnet violations occur on L2, not on the multi-document L4 tier. Within L2, violating runs have 9.1--13.2pp lower calibrated success than compliant runs, but this comparison is endogenous: an initial difficulty or failure may itself trigger another call. We therefore neither attribute the difference causally to repeated delegation nor claim that violations are harmless. The scaling results describe the observed prompt-constrained behavior; a hard single-call enforcement or compliant-only rerun is required to estimate strict protocol performance. However, for the purpose of demonstrating capability transfer, this is not necessary.

\end{document}